\documentclass[10pt,twocolumn,letterpaper]{article}

\usepackage[pagenumbers]{cvpr} 

\usepackage[T1]{fontenc}

\usepackage{array,longtable,colortbl}

\usepackage{stfloats}

\usepackage{framed}
\newcounter{promptbox}
\makeatletter
\define@key{promptbox}{label}{\label{#1}}
\newenvironment{promptbox}[2][]{%
  \ifdefined\nolinenumbers\nolinenumbers\fi
  \setlength{\fboxsep}{6pt}%
  \begin{framed}%
  \refstepcounter{promptbox}%
  \setkeys{promptbox}{#1}%
  \small\setlength{\parindent}{0pt}\setlength{\parskip}{4pt}%
  \textbf{Box \thepromptbox. #2}\par\nobreak\smallskip
}{\end{framed}}
\makeatother

\definecolor{cvprblue}{rgb}{0.21,0.49,0.74}
\usepackage[pagebackref,breaklinks,colorlinks,allcolors=cvprblue]{hyperref}

\def\confName{CVPR}
\def\confYear{2027}

\title{ReViSE: From Expert Intervention to Corrective Visual Supervision \\for Iterative Policy Improvement}

\newcommand{\projecthomepage}{http://ursulalujun.github.io/ReViSE-Homepage/}
\author{%
Xiaoya Lu\textsuperscript{1,2,*}\quad
Zhichao Wu\textsuperscript{3,*}\quad
Sukai Wang\textsuperscript{1,*}\quad
Zeren Chen\textsuperscript{4}\quad
Wenyuan XIE\textsuperscript{2}\\
Feng Han\textsuperscript{4}\quad
Runkun Ju\textsuperscript{1}\quad
Xiaowei Cai\textsuperscript{1}\quad
Chiming Liu\textsuperscript{1}\quad
Lu Sheng\textsuperscript{4}\\
Wei Shan\textsuperscript{1}\quad
Maoqing Yao\textsuperscript{1}\quad
Jing Shao\textsuperscript{5,\textdagger}\quad
Guanghui Ren\textsuperscript{1,\textdagger}\\[4pt]
{\small \textsuperscript{1}AGIBOT Innovation (Shanghai) Technology Co., Ltd.}\\
{\small \textsuperscript{2}Shanghai Jiao Tong University\quad
\textsuperscript{3}Nanjing University}\\
{\small \textsuperscript{4}Beihang University\quad
\textsuperscript{5}Shanghai Artificial Intelligence Laboratory}\\[2pt]
{\small \textsuperscript{*}Equal contribution.\quad
\textsuperscript{\textdagger}Corresponding authors.}\\[5pt]
{\fontsize{10.8pt}{13.2pt}\selectfont HomePage: \href{\projecthomepage}{\texttt{\projecthomepage}}}
}

\newcommand{\affiliationlogo}[1]{%
    \raisebox{-.5\height}{\includegraphics[height=23pt]{fig/affiliations/#1.png}}%
}
\newcommand{\affiliationbanner}{%
    \noindent\makebox[\textwidth][s]{%
        \affiliationlogo{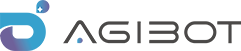}\hfill
        \affiliationlogo{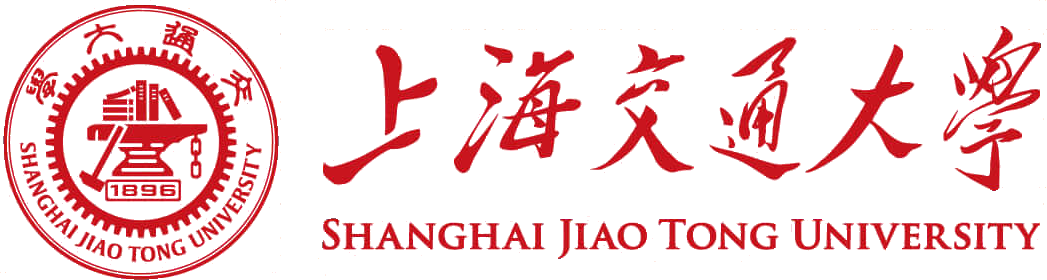}\hfill
        \affiliationlogo{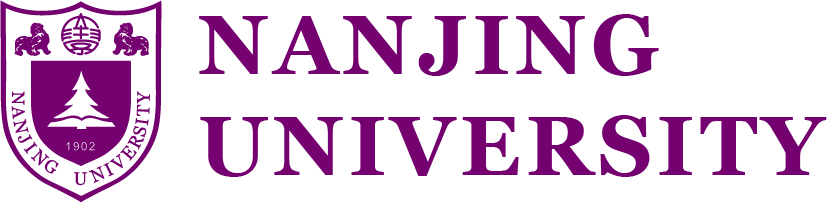}\hfill
        \affiliationlogo{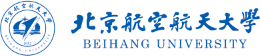}%
    }\par
    \vskip 7pt
    {\color{cvprblue}\hrule height .55pt}%
    \vskip 16pt
}

\makeatletter
\patchcmd{\@maketitle}
    {\iftoggle{cvprrebuttal}{\vspace*{-.3in}}{\vskip .375in}}
    {\iftoggle{cvprrebuttal}{\vspace*{-.3in}}{%
        \iftoggle{cvprfinal}{\affiliationbanner}{\vskip .375in}}}
    {}{\PackageError{revise}{Could not insert the affiliation banner}{Check the definition of \string\@maketitle.}}
\patchcmd{\@maketitle}{\vspace*{12pt}}
    {\iftoggle{cvprfinal}{\vspace*{5.55pt}}{\vspace*{12pt}}}
    {}{\PackageError{revise}{Could not adjust spacing below the homepage}{Check the definition of \string\@maketitle.}}
\patchcmd{\@maketitle}{\vspace*{24pt}}{\vspace*{12pt}}
    {}{\PackageError{revise}{Could not adjust spacing above the authors}{Check the definition of \string\@maketitle.}}
\apptocmd{\@maketitle}{\noindent\begin{minipage}{\textwidth}
  \centering
  \includegraphics[width=\linewidth]{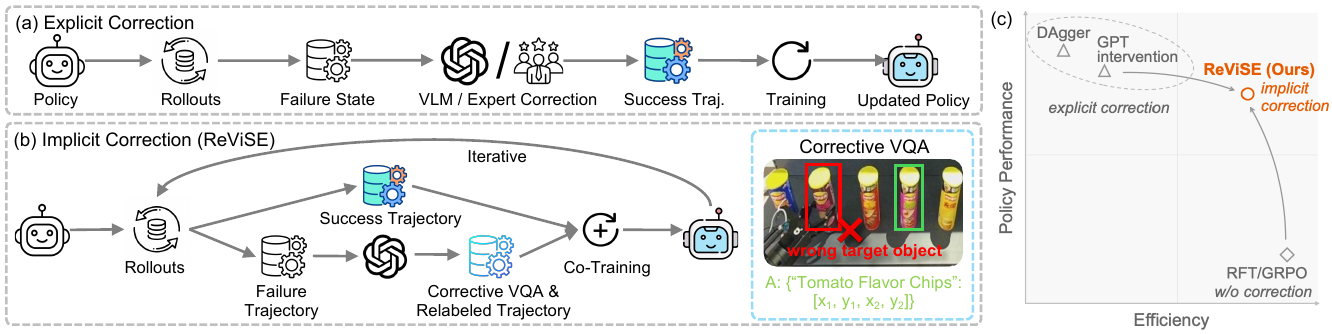}
  \captionof{figure}{\textbf{(a)} Explicit correction pipeline. \textbf{(b)} Implicit correction pipeline. \textbf{(c)} Schematic performance-efficiency trade-off: \Method{} strikes a balance between policy performance and correction efficiency. For VLM-based correction, fewer tokens indicate higher efficiency.}
  \label{fig:teaser}
\end{minipage}\par
\vskip 26pt
}
    {}{\PackageError{revise}{Could not insert the teaser}{Check the definition of \string\@maketitle.}}
\makeatother

\begin{document}
\maketitle
\begin{abstract}
To adapt pretrained vision-language-action (VLA) policies to new environments, self-improvement methods train on rollouts collected by the policies themselves.
Successful rollouts tend to come from cases the policy can already handle, leaving little direct supervision for challenging cases where it repeatedly fails.
Some methods address these failures by directly correcting action trajectories, often requiring expert intervention or repeated queries to external models.
To reduce the cost of policy correction, we introduce \textbf{Reflective Visual Supervision for Embodied Policies (\Method{})}, an iterative framework that co-trains a VLA policy on corrective vision-language examples from its own failed rollouts.
A frontier vision-language model diagnoses failed rollouts offline and guides the annotation of what to manipulate, how to approach it, and how to interact with it under the original instruction.
We co-train the policy on corrective VQA generated from failed rollouts and on action data from successful and instruction-relabeled failed rollouts, improving the shared backbone for action prediction.
On LIBERO-PRO, \Method{} improves over three rounds and surpasses the strongest baseline by 8.40\% under task perturbations at the same rollout budget. 
On real-world retail tasks, three iterations of \Method{} raise the success rate by 11.73\% over rejection sampling fine-tuning.
\end{abstract}
    
\section{Introduction}
\label{sec:intro}

Large-scale behavior cloning from human demonstrations~\cite{chi2023diffusionpolicy,zhao2023act} has enabled pretrained vision-language-action (VLA) models to perform diverse manipulation tasks from natural-language instructions~\cite{brohan2023rt2,kim2024openvla,pi2025pi05}.
However, pretrained policies can still exhibit persistent task- and scene-specific failures in a target deployment environment~\cite{zhou2026liberopro}.
%
%
For example, a VLA policy capable of grasping objects may still pick up the wrong item when following an instruction in that environment.
This ``last-mile'' adaptation problem remains a major obstacle to practical deployment~\cite{li2025reflectionvla}.

%
%
%

Self-improvement methods offer a way to adapt a policy in its deployment environment.
Rejection sampling fine-tuning (RFT) learns from successful rollouts~\cite{yuan2023scaling}, while reinforcement learning~\cite{williams1992reinforce} can improve the policy using task rewards~\cite{walke2022ariel,yang2023robofume,sharma2023selfimproving,mark2024parl,tan2025ript,lu2025vlarl,xu2026lfh,bousmalis2023robocat}.
However, progress can plateau when a policy rarely succeeds on a challenging task: RFT has few successful rollouts to learn from, and sparse task-completion rewards offer little guidance on how to correct recurring failures.

%
%
%

External corrective guidance can help break this plateau by specifying what the policy should do differently to fulfill the original instruction.
However, directly correcting action trajectories with external guidance can incur substantial costs.
As shown in~\cref{fig:teaser}(a), DAgger~\cite{ross2011dagger} queries an expert for action labels at policy-visited states, while PLD~\cite{xiao2025pld} trains task-specific residual RL specialists to recover from policy failures.
General-purpose foundation models, such as GPT-6 Astra~\cite{openai2026gpt6astra}, offer an automated alternative to human expert intervention~\cite{zhou2024soar,zhou2026gptcontrol,lin2026fastharness,li2024scvla}. 
Yet generating precise, executable 7D end-effector poses remains challenging, and refining these poses through repeated model queries increases token consumption (averaging $12.5M$ tokens per episode~\cite{su2026astra}) and the time ($8.6$--$10.8$ times as long as VLA policies~\cite{zhou2026gptcontrol}) required for trajectory correction.
These costs hinder iterative autonomous improvement of robot policies across new environments at scale, motivating a key question: Can we achieve lower-cost policy correction by bypassing explicit trajectory correction?

A promising route is to turn external guidance into visual supervision grounded in failed-rollout observations.
Given these observations and the original instruction, an external VLM can draw on its pretrained knowledge to infer what to manipulate, how to approach it, and how to interact with it.
Such scene-grounded vision-language supervision can refine the representations underlying action prediction, helping a pretrained policy apply its existing manipulation skills more effectively~\cite{zhang2025grinningface,lin2026cotraining,yin2026etc}.
Meanwhile, clearly completed behaviors in failed rollouts can provide action supervision through relabeling instructions to match their achieved behaviors~\cite{xu2026lfh}.
The visual supervision specifies corrections under original instruction, while the relabeled trajectories teach the behaviors actually accomplished.

In this way, we propose \textbf{Re}flective \textbf{Vi}sual \textbf{S}upervision for \textbf{E}mbodied Policies (\textbf{ReViSE}), an iterative policy improvement framework that balances policy performance and correction efficiency through implicit correction, as illustrated in \cref{fig:teaser}(c).
A frontier VLM diagnoses each failed rollout and selectively generates corrective visual question answering (VQA) pairs to address errors in target grounding, approach, or interaction.
Whereas trajectory-derived reasoning annotations are grounded in demonstrated behavior~\cite{chen2025ecotlite}, our VQA specifies the corrections needed to fulfill the original instruction in the failed scene. 
When the policy selects the wrong object, the VQA identifies the intended target and its bounding box (\cref{fig:teaser}(b)). 
We co-train the policy on corrective VQA and action data from successful and hindsight-relabeled rollouts through a shared vision-language backbone.
The VQA objective updates the visual representations consumed by the action head, while the action objective trains motor execution, providing a mechanism for visual corrections to influence subsequent actions.
After each update, we regenerate corrective VQA from the updated policy's failures, adapting the auxiliary supervision to its evolving weaknesses.

We evaluate \Method{} on LIBERO-PRO~\cite{zhou2026liberopro} and real-world retail picking and restocking tasks.
After three iterations with \Base{}, \Method{} exceeds PLD by 8.40 percentage points (pp) on LIBERO-PRO under task perturbations at matched rollout budgets, and RFT by 11.73~pp in real-world task success.
\Method{} also strikes a favorable performance-efficiency trade-off against GPT-Intervention, retaining 90.3\% of its success rate with 87.0\% lower token consumption.
Together, these results support corrective vision-language supervision as a feasible way to efficiently improve policy performance without explicit trajectory correction.
This provides a practical route toward iterative improvement of VLA policies, and a building block for robotic systems that learn from their own experience and progressively adapt to new environments.

\section{Related Work}
\label{sec:related_work}

\noindent\textbf{Autonomous Improvement of Robot Policies.}
Autonomous policy improvement uses self-collected experience for reward-driven reinforcement learning (RL)~\cite{kalashnikov2021mtopt,walke2022ariel,sharma2023selfimproving,yang2023robofume,mark2024parl,guo2025irevla,tan2025ript,lu2025vlarl} or supervised self-training~\cite{bousmalis2023robocat,zhou2024soar,xiao2025pld}, such as rejection fine-tuning (RFT)~\cite{yuan2023scaling} on successful rollouts.
However, learning only from successes favors easy scenes, while challenging scenes provide few or no examples, potentially leaving persistent failures unresolved.
LfH~\cite{xu2026lfh} applies hindsight relabeling to VLA RL, assigning failed rollouts instructions that describe their achieved behaviors.
Although these methods improve data utilization, they provide limited explicit guidance on correcting failures under the original instruction.
Other approaches offer more direct guidance~\cite{sontakke2023roboclip,wang2024rlvlmf,duan2024aha,guo2023doremi}: SOAR~\cite{zhou2024soar} steers a goal-conditioned policy with diffusion-generated visual subgoals during execution, while PLD~\cite{xiao2025pld} trains task-specific residual RL specialists and distills their recovery trajectories into a generalist.
Reflection-Based Task Adaptation~\cite{li2025reflectionvla} converts failure analysis into dense rewards for RL alongside supervised learning on successful trajectories.
Our approach retains hindsight-relabeled action supervision and constructs vision-language supervision to improve instruction-conditioned grounding and interaction, even in scenes without successful rollouts.

\noindent\textbf{Vision-Language Supervision for Robot Policies.}
Rapid advances in video understanding and spatial reasoning have enabled vision-language models (VLMs) to support robot learning through visual or embodied representation learning~\cite{majumdar2023vc1,karamcheti2023voltron,chen2024spatialvlm,yuan2024robopoint,sermanet2023robovqa,chen2025robo2vlm}.
Specifically, VLA co-training connects semantic and spatial understanding to action prediction by jointly optimizing vision-language and action objectives through a shared backbone, as in RT-2~\cite{brohan2023rt2} and $\pi_{0.5}$~\cite{pi2025pi05}.
ECoT~\cite{zawalski2024ecot} and ECoT-Lite~\cite{chen2025ecotlite} use trajectory-derived reasoning supervision, with ECoT-Lite retaining its benefits without explicit reasoning at inference.
Lin et al.~\cite{lin2026cotraining} and GrinningFace~\cite{zhang2025grinningface} highlight the importance of matching auxiliary supervision to robot tasks and observations, while ETC~\cite{yin2026etc} incorporates scene grounding, affordance, planning, and image-plane trajectory supervision into embodied pretraining and action co-training.
These findings motivate our use of corrective vision-language supervision to internalize high-level guidance in the representations underlying action prediction.

\section{Foundations of \Method{}}
\label{sec:preliminary}

\subsection{Formulation of Co-Training}
\label{sec:vqa_cotraining}

In the co-training formulation of Lin \emph{et al.}~\cite{lin2026cotraining}, continuous action prediction and autoregressive visual question answering (VQA) are jointly optimized through a shared vision-language backbone. Let $\pi_\theta$ denote a VLA policy with parameters $\theta$. Given a language instruction $g$ and an observation $o_t=(I_t^{1:N_{\mathrm{cam}}},s_t)$, comprising $N_{\mathrm{cam}}$ camera views and robot state $s_t$, the policy predicts an action chunk $A_t=(a_t,\ldots,a_{t+H-1})$ of horizon $H$. Let $\mathcal{D}^{\mathrm{act}}$ denote the action dataset, from which training windows $(o_t,g,A_t)$ are sampled. The VQA dataset $\mathcal{D}^{\mathrm{vqa}}=\{(I,q,y)\}$ consists of triples containing an image $I$, a question $q$, and an answer $y$. The action head $v_\theta$ and token predictor $p_\theta$ share the backbone, allowing VQA supervision to update the representations used for control.

\vspace{+0.5mm}
\noindent\textbf{Action objective.}
Continuous action prediction is trained with flow matching. Given Gaussian noise $\epsilon\sim\mathcal{N}(0,\mathbf{I})$ and a flow time $u\in[0,1]$, the noisy action chunk is defined by linear interpolation between noise and the target action chunk:
\begin{equation}
A_t^u=uA_t+(1-u)\epsilon.
\label{eq:flow_interpolation}
\end{equation}
The action head learns the corresponding velocity field by minimizing
\begin{equation}
\begin{aligned}
&\mathcal{L}_{\mathrm{FM}}(\theta;\mathcal{D}^{\mathrm{act}})\\
&\quad=\mathbb{E}_{\mathcal{D}^{\mathrm{act}},u,\epsilon}\!\left[
\left\|v_\theta(o_t,g,A_t^u,u)-(A_t-\epsilon)\right\|_{\mathrm{valid}}^2
\right],
\end{aligned}
\label{eq:flow_loss}
\end{equation}
where $\|\cdot\|_{\mathrm{valid}}^2$ averages squared error over valid action entries, excluding padding.

\noindent\textbf{VQA objective.}
For $(I,q,y)\in\mathcal{D}^{\mathrm{vqa}}$, let $x_{1:M}$ denote the tokenized question--answer conversation and $\mu_j$ indicate assistant-answer positions. The autoregressive objective is
\begin{equation}
\begin{aligned}
&\mathcal{L}_{\mathrm{VQA}}(\theta;\mathcal{D}^{\mathrm{vqa}})\\
&\quad=-\mathbb{E}_{\mathcal{D}^{\mathrm{vqa}}}\!\left[
\frac{\sum_{j=1}^{M}\mu_j\log p_\theta(x_j\mid I,x_{<j})}
{\sum_{j=1}^{M}\mu_j}
\right].
\end{aligned}
\label{eq:vqa_loss}
\end{equation}
Image tokens, question tokens, and padding are masked from the loss. Sampling action batches with probability $\rho$ and VQA batches with probability $1-\rho$ gives the expected co-training objective
\begin{equation}
\begin{aligned}
\mathcal{L}_{\mathrm{co}}(\theta)
&=\rho\lambda_a\mathcal{L}_{\mathrm{FM}}(\theta;\mathcal{D}^{\mathrm{act}})\\
&\quad+(1-\rho)\lambda_v\mathcal{L}_{\mathrm{VQA}}(\theta;\mathcal{D}^{\mathrm{vqa}}),
\end{aligned}
\label{eq:joint_loss}
\end{equation}
where $\lambda_a$ and $\lambda_v$ weight the two branches. At inference, the policy predicts actions directly from $(o_t,g)$ without generating VQA answers.

\begin{table}[t]
    \centering
    \small
    \caption{Chips pick-up results over 18 grasping trials per policy across three object arrangements absent from the training data. Gains are defined as $\Delta = \text{Co-Training} - \text{Self-Training}$ and reported in percentage points (pp). IFR: Instruction-Following Rate, SR: Success Rate.}  
    \label{tab:chips_results}
    \begin{tabular}{@{}lcccc@{}}
        \toprule
         
        & Baseline
        & Self-Training
        & Co-Training
        & $\Delta_{\mathrm{Co}-\mathrm{Self}}$ \\
        \midrule
        IFR ($\uparrow$)
        & 33.33\%
        & 44.44\%
        & 83.33\%
        & \gain{\textbf{38.89}} \\
        SR ($\uparrow$)
        & 27.78\%
        & 33.33\%
        & 55.56\%
        & \gain{\textbf{22.22}} \\
        \bottomrule
    \end{tabular}
\end{table}

\begin{figure}[t]
    \centering
    \includegraphics[width=\columnwidth]{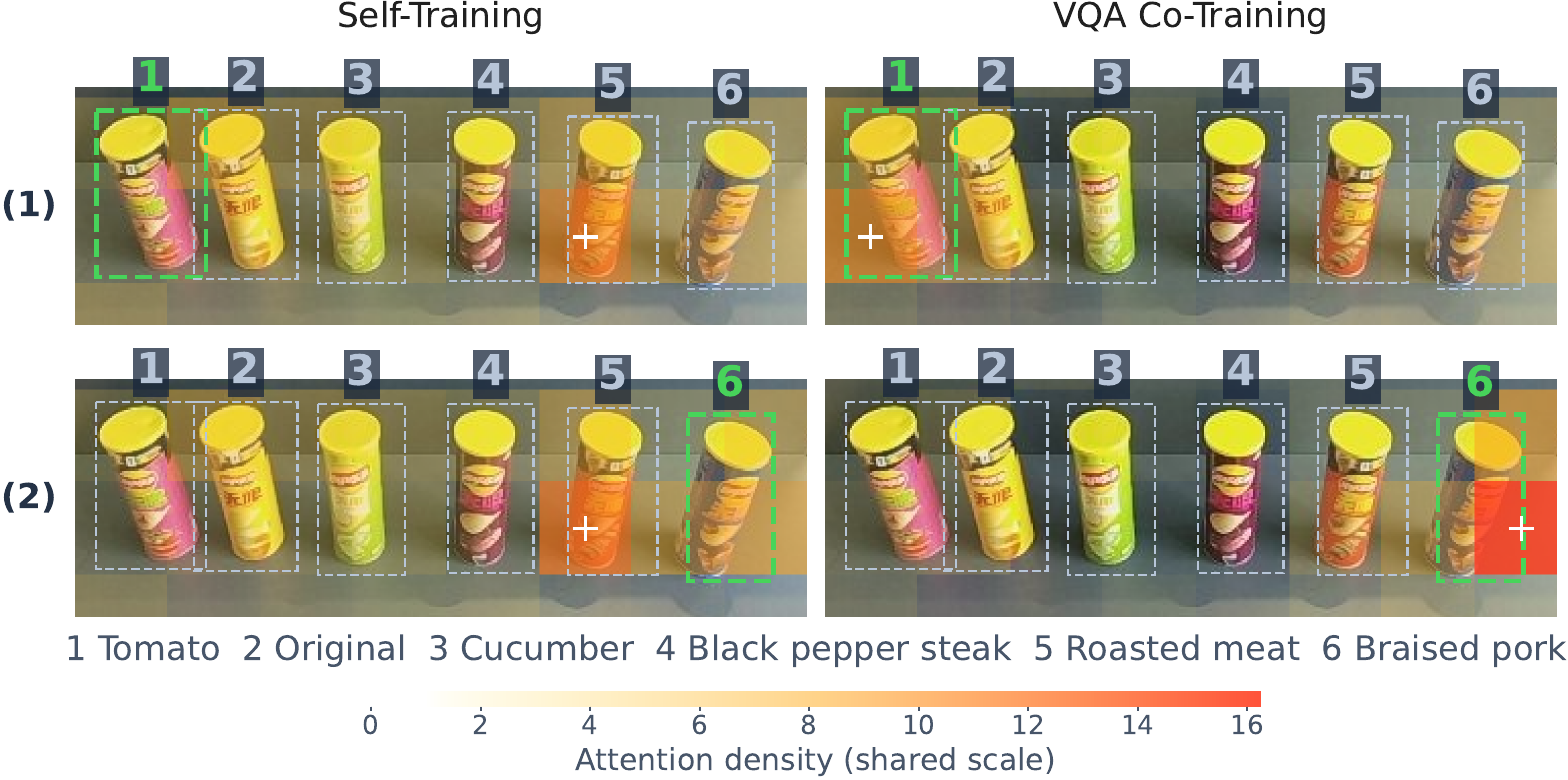}
    \caption{
        Attention maps for Self-Training and VQA Co-Training, extracted using the same input prompts as for action prediction.
        \textbf{(1) Instruction:} Pick up the Lay's Tomato Flavor Bucket
        Chips from shelf.
        \textbf{(2) Instruction:} Pick up the Lay's Canister Savory
        Braised Pork Flavor Chips from shelf.
    }
    \label{fig:attn_map}
    \vspace{-1em}
\end{figure}

\subsection{Pilot Study}
\label{sec:probe_experiment}

We conduct a probe experiment to assess whether corrective VQA can improve a pretrained policy without requiring corresponding corrective action trajectories.
The task evaluates instruction following and target selection in a new scene containing six varieties of canned potato chips from the same brand on a shelf. The robot must pick up the variety specified by the instruction.
We collect 200 rollouts from the pretrained VLA baseline and annotate failed rollouts with corrective VQA pairs that identify the instructed target and its bounding box.
We then compare two fine-tuning settings: \emph{Self-Training}, which uses only the successful trajectories from these rollouts, and \emph{Co-Training}, which uses the same successful trajectories together with corrective VQA from the failures.

As shown in \cref{tab:chips_results}, Co-Training improves IFR and SR over Self-Training by 38.89 and 22.22 percentage points, respectively.
To examine how VQA co-training affects target grounding during action prediction, we visualize attention maps from the shared VLM backbone for the same scene under two instructions specifying different targets (see Appendix A for details).
\Cref{fig:attn_map} shows that Co-Training directs attention toward the instructed target, whereas Self-Training attends to the same distractor under both instructions.
Together with the performance gains, these attention patterns suggest that the target-recognition capability acquired through VQA co-training is activated during action generation and helps guide the policy toward the instructed target.
These results support corrective VQA as a source of supervision for implicit policy correction and motivate the iterative framework described next.

\begin{figure*}[t]
  \centering
  \includegraphics[width=0.9\linewidth]{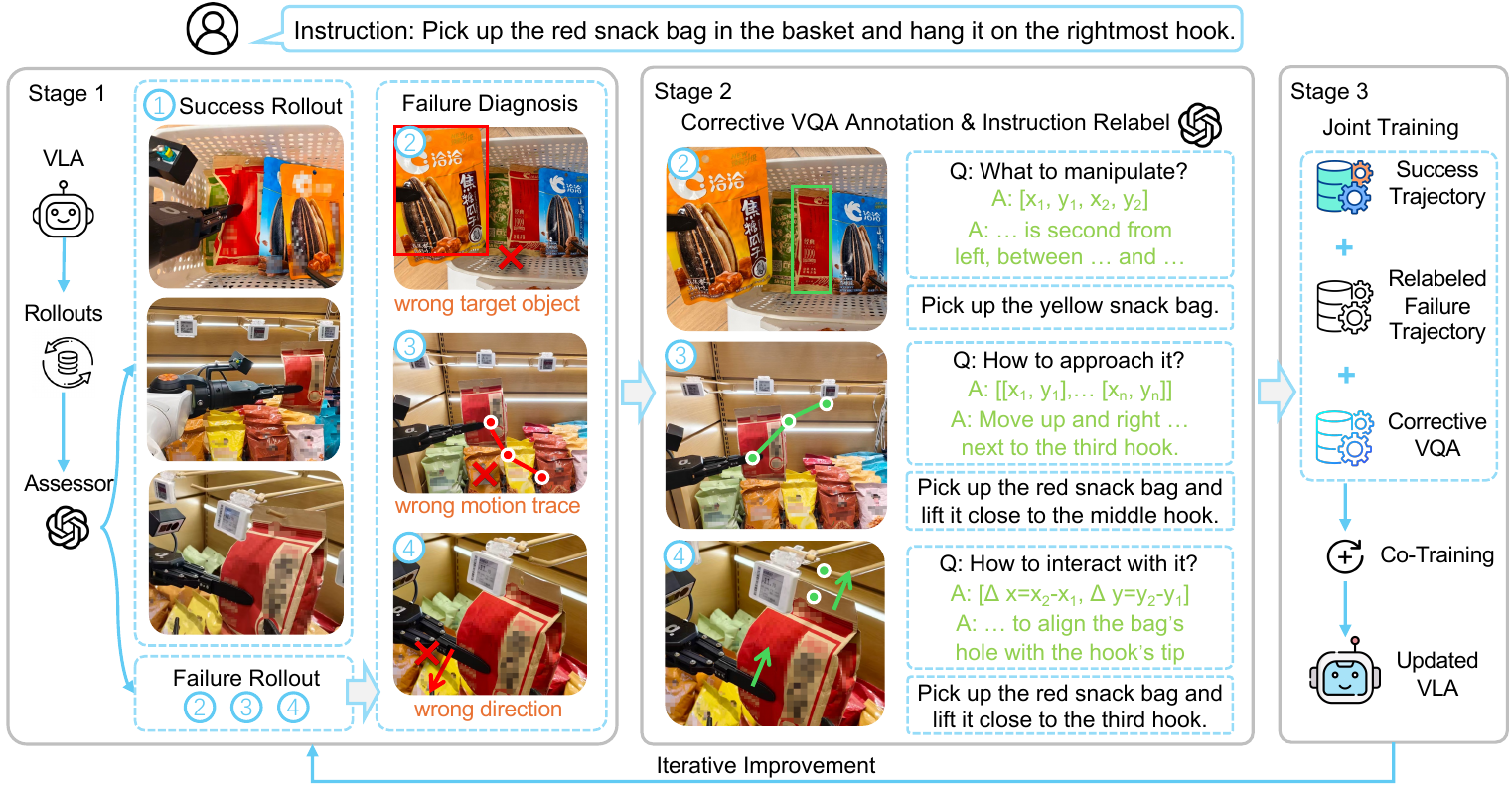}
  \caption{Overview of the ReViSE pipeline, which iterates through rollout collection with outcome assessment and failure diagnosis, failure-driven annotation, and joint policy training.}
  \label{fig:pipeline}
  \vspace{-1em}
\end{figure*}

\section{Practical Implementation}
\label{sec:method}

\Method{} adapts a pretrained VLA policy to a new environment through repeated cycles of rollout collection, failure-driven annotation, and joint training (\cref{fig:pipeline}). First, we collect rollouts with the current policy, assess their outcomes, and diagnose failures. Second, we derive two complementary forms of supervision from failed rollouts: corrective embodied VQA specifies the intended target, interaction point, and approach path under the original instruction, while hindsight relabeling assigns revised instructions to trajectories with clearly completed behaviors. Third, we jointly train the policy on successful trajectories, relabeled trajectories, and corrective VQA. We repeat this process with the updated policy to address its remaining failures.

\subsection{Stage 1: Collection and Assessment}
\label{sec:method_collection}

At iteration $k$, we deploy the current policy $\pi_{\theta_k}$ on a set of language-conditioned tasks. Using the notation in \cref{sec:vqa_cotraining}, the policy predicts $A_t$ from observation $o_t$ and instruction $g$. Execution produces a trajectory $\tau=(o_0,a_0,\ldots,o_T)$, for which we retain the observations, executed actions, instruction, and outcome. We keep the policy parameters fixed throughout collection so that all rollouts in an iteration are generated by the same policy.

\vspace{+1em}
\noindent\textbf{Outcome assessment.}
Given a rollout $\tau$ with instruction $g$, let $\mathcal{F}_\tau=\{t_1,\ldots,t_{N_{\mathrm{hist}}},T\}$ denote the indices of $N_{\mathrm{hist}}$ historical frames sampled uniformly over $[0,T)$ and the terminal frame at time $T$.
We query a frontier VLM with $g$ and the temporally ordered head-camera sequence $\mathbf{I}_\tau=(I_t^{\mathrm{head}})_{t\in\mathcal{F}_\tau}$. The instruction specifies the intended behavior, while the historical frames provide context for interpreting the terminal state. Serving as an \emph{assessor}, the VLM outputs an outcome label $s_\tau\in\{0,1\}$, where $s_\tau=1$ denotes success under $g$. For $s_\tau=0$, it additionally returns an error category $c_\tau$ and a concise failure description $r_\tau$.

We distinguish between two failure categories: \emph{goal mismatch}, in which the robot pursues a behavior inconsistent with the instruction, and \emph{execution failure}, in which it attempts the intended task but fails to complete it. Execution failures include affordance-related mistakes, such as grasping a teapot by its body instead of its handle for pouring.

In simulators with ground-truth outcome labels, $s_\tau$ is provided by the environment, and the assessor is queried only to obtain $(c_\tau,r_\tau)$ for failed rollouts. The labels $s_\tau$ partition the collected trajectory--instruction pairs into a success set $\mathcal{D}_k^{\mathrm{succ}}$ and a failure set $\mathcal{D}_k^{\mathrm{fail}}$. Successful trajectories supply action supervision directly, while failed trajectories proceed to the annotation branches below.

\subsection{Stage 2: Failure-Driven Annotation}
A failed rollout can reveal both what went wrong and what the robot nevertheless accomplished. Guided by the diagnoses from Stage 1, we construct corrective VQA to specify how to proceed with the original task and use hindsight relabeling to describe clearly completed behaviors.

\subsubsection{Corrective VQA Annotation}
Corrective vision-language supervision is constructed from failed rollouts in two steps: a frontier VLM first generates VQA pairs as an \emph{annotator} and then verifies them as a \emph{filter}, retaining accepted pairs for training.

\vspace{+1em}
\noindent\textbf{Guidance dimensions and VQA modalities.}
The annotator receives $(\mathbf{I}_\tau,g,c_\tau,r_\tau)$ and uses the temporal context and failure diagnosis to generate corrective VQA pairs specifying how the robot should proceed with the original task. For each frame $t\in\mathcal{F}_\tau$, it outputs an instruction-conditioned question $q_{t,m}(g)$ and a corrective answer $y_{t,m}$ grounded in that frame, where $m$ indexes the annotations for the frame.
The answers use two VQA modalities: \emph{numerical values}, expressed as spatial coordinates or discrete states, and \emph{natural language}.
As illustrated in \cref{fig:pipeline}, the annotator selects from three guidance dimensions based on the failure diagnosis and generates VQA pairs in both modalities for each selected dimension:
\begin{itemize}
    \item \textbf{What to manipulate?}
    \emph{Target grounding} identifies the object or destination relevant to the current task phase. Numerical-value answers specify a bounding box $b_t=(x_1,y_1,x_2,y_2)$, while natural-language answers describe the target through its appearance and spatial relations.

    \item \textbf{How to approach it?}
    \emph{Approach guidance} specifies how the gripper should move toward the intended interaction location. Answers can provide an ordered sequence of image-plane waypoints $P_t=(p_t^1,\ldots,p_t^L)$ and a natural-language route description. 
    The annotator is explicitly instructed to avoid obstacles when planning approach paths.

    \item \textbf{How to interact with it?}
    \emph{Interaction guidance} specifies how to perform the intended interaction. Numerical-value answers can provide a set of grasp, contact, or alignment points $\mathcal{P}_t^{\mathrm{int}}=\{(x_t^j,y_t^j)\}_{j=1}^{K_t}$ with $K_t\geq1$, an image-plane direction vector $d_t=(\Delta x,\Delta y)$, or a binary gripper command in $\{0,1\}$, with the mapping to opening and closing defined by the robot's gripper action space.
    Natural-language answers describe the corresponding interaction, such as grasping a teapot by its handle or opening the gripper to release an object.
    
\end{itemize}
For example, in Hook Restocking, failing to align the bag hole with the hook tip constitutes an \emph{execution failure}. The annotator selects \emph{How to interact with it?} and generates questions about the locations of the bag hole and hook tip, as well as the direction of motion needed to align them. 

\vspace{+1em}
\noindent\textbf{Annotation filtering.}
The filter evaluates each candidate answer $y_{t,m}$ using the current frame $I_t^{\mathrm{head}}$, question $q_{t,m}(g)$, and original instruction $g$.
For coordinate-based answers, we overlay the spatial annotations on the frame to support visual verification. Across all guidance dimensions and VQA modalities, the filter checks whether the answer is visually grounded and consistent with both the instruction and the question. It returns an acceptance indicator $z_{t,m}\in\{0,1\}$, with $z_{t,m}=1$ denoting acceptance.

We pool the accepted annotations in both VQA modalities across failed rollouts. Each retained frame--question--answer triple is serialized as a VQA example. Image coordinates are normalized to $[0,1000]$ and encoded as integers, while direction vectors are represented as signed displacements in the same coordinate system. The resulting dataset is
\begin{equation}
    \mathcal{D}^{\mathrm{vqa}}_k
    =
    \left\{
        \left(I_t^{\mathrm{head}}, q_{t,m}(g), y_{t,m}\right)
        \,\middle|\, z_{t,m}=1
    \right\},
    \label{eq:corrective_vqa}
\end{equation}
where examples are pooled over $(\tau,g)\in\mathcal{D}_k^{\mathrm{fail}}$ and $t\in\mathcal{F}_\tau$.

\begin{figure*}[ht]
    \centering
    \includegraphics[width=\textwidth]{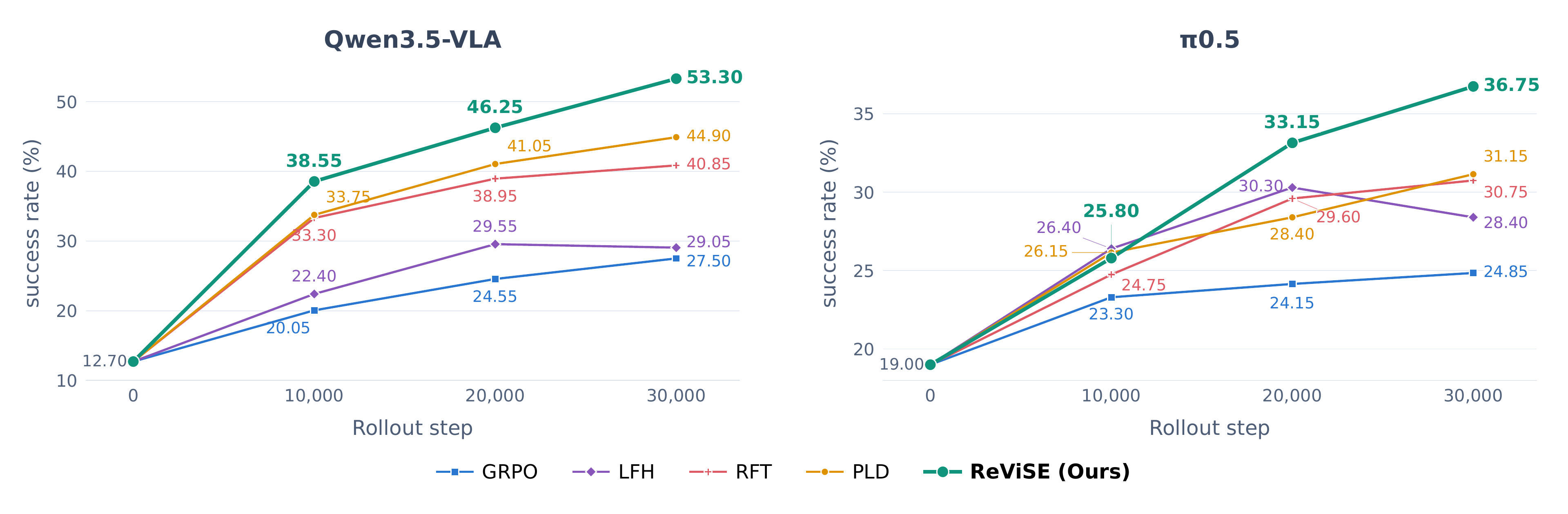}
    \caption{Success rates under task perturbations on LIBERO-PRO
    with Qwen3.5-VLA and $\pi_{0.5}$ backbones.
    }
    \label{fig:task_comparison}
\end{figure*}

\subsubsection{Hindsight Instruction Relabeling}
Following the hindsight principle of LfH~\cite{xu2026lfh}, a trajectory that fails to satisfy $g$ may nevertheless fulfill an alternative instruction $g'$. For example, a robot instructed to place a mug in a bowl may place a different object in the bowl, or it may pick up the mug without completing the placement. In the first case, the revised instruction names the object actually placed; in the second, it describes the completed pick-up subtask. We retain the original instruction for corrective VQA and use $g'$ for action supervision.

We use a frontier VLM as a \emph{relabeler}, with the same inputs $(\mathbf{I}_\tau,g,c_\tau,r_\tau)$ as the annotator. It returns a behavior description $h_\tau$ and a corresponding hindsight instruction $g'$ only when the trajectory clearly demonstrates that the behavior was completed.
Trajectories without a clearly completed behavior are excluded from hindsight relabeling. For each accepted relabel, we pair the original full episode $\tau$ with $g'$ and combine these pairs with the successful trajectories to form the action dataset:
\begin{equation}
\mathcal{D}_k^{\mathrm{act}}
=\mathcal{D}_k^{\mathrm{succ}}
\cup\left\{(\tau,g')\right\}.
\label{eq:action_dataset}
\end{equation}
Thus, a failed rollout can supply action supervision for an achieved behavior and corrective visual supervision for its original goal.

\begin{table*}[!t]
    \centering
    \begin{minipage}{\textwidth}
\centering
    \captionof{table}{Real-world performance of RFT and ReViSE with \Base{} after three
    improvement iterations each, compared with the initial baseline.
    IFR: instruction-following rate; SR: success rate.
    Gains $\Delta = \mathrm{ReViSE} - \mathrm{RFT}$
    and reported in percentage points.}
    \label{tab:real_world_performance}
    \resizebox{0.9\textwidth}{!}{%
    \begin{tabular}{@{}l*{10}{c}@{}}
        \toprule
        & \multicolumn{2}{c}{Mixed Picking (36)}
        & \multicolumn{2}{c}{Same-Category Picking (60)}
        & \multicolumn{2}{c}{Same-Brand Picking (48)}
        & \multicolumn{2}{c}{Hook Restocking (18)}
        & \multicolumn{2}{c}{Average (162)} \\
        \cmidrule(lr){2-3}
        \cmidrule(lr){4-5}
        \cmidrule(lr){6-7}
        \cmidrule(lr){8-9}
        \cmidrule(lr){10-11}
        Method
        & IFR & SR
        & IFR & SR
        & IFR & SR
        & IFR & SR
        & IFR & SR \\
        \midrule
        Baseline
        & 52.78\% & 47.22\%
        & 26.67\% & 18.33\%
        & 31.25\% & 29.17\%
        & 44.44\% & 5.56\%
        & \textbf{35.80\%} & \textbf{26.54\%} \\
        RFT
        & 66.67\% & 52.78\%
        & 48.33\% & 41.67\%
        & 47.92\% & 37.50\%
        & 61.11\% & 16.67\%
        & \textbf{53.09\%} & \textbf{40.12\%} \\
        ReViSE
        & 83.33\% & 58.33\%
        & 60.00\% & 50.00\%
        & 77.08\% & 58.33\%
        & 66.67\% & 27.78\%
        & \textbf{70.99\%} & \textbf{51.85\%} \\
        \midrule
        $\Delta_{\mathrm{ReViSE}-\mathrm{RFT}}$
        & \gain{16.66} & \gain{5.55}
        & \gain{11.67} & \gain{8.33}
        & \gain{29.16} & \gain{20.83}
        & \gain{5.56} & \gain{11.11}
        & \gain{\textbf{17.90}} & \gain{\textbf{11.73}} \\
        \bottomrule
    \end{tabular}%
    }
    \end{minipage}
    \vspace{-1em}
\end{table*}

\subsection{Stage 3: Joint Action and VQA Training}
\label{sec:method_cotraining}

At iteration $k$, we apply the co-training objective in \cref{eq:joint_loss} to the action dataset $\mathcal{D}_k^{\mathrm{act}}$ from \cref{eq:action_dataset} and the corrective VQA dataset $\mathcal{D}_k^{\mathrm{vqa}}$ from \cref{eq:corrective_vqa}. The flow-matching loss $\mathcal{L}_{\mathrm{FM}}$ trains action prediction on successful trajectories and accepted hindsight relabels, while $\mathcal{L}_{\mathrm{VQA}}$ trains corrective answer prediction on observations from failed rollouts under their original instructions.
Starting from $\pi_{\theta_k}$, we optimize this objective on the current iteration's curated data to obtain $\pi_{\theta_{k+1}}$. The updated policy then collects rollouts for the next iteration.

We instantiate \Method{} with two pretrained VLA policies, \Base{} and $\pi_{0.5}$~\cite{pi2025pi05}. \Base{} consists of a Qwen3.5-VL-4B backbone and a flow-matching diffusion transformer action head $v_\theta$. The backbone encodes camera observations and language, while the action head attends to its intermediate hidden states through layerwise cross-attention and additionally conditions on robot state $s_t$ (see Appendix C). Both components are trainable, allowing corrective VQA supervision to update the shared representations used for action prediction.
We use GPT-6.1 Sol~\cite{openai2026gpt61sol} for all frontier-VLM queries throughout the pipeline. For each rollout, we uniformly sample $N_{\mathrm{hist}}=4$ historical frames and include the terminal frame.
Additional details for \Base{} are provided in Appendix D.

\section{Experiment}
\label{sec:exp}

\subsection{Experimental Setup}
We evaluate \Method{} on LIBERO-PRO~\cite{zhou2026liberopro} using both \Base{} and $\pi_{0.5}$~\cite{pi2025pi05}.
For each VLA backbone, we run three improvement iterations on LIBERO-PRO, covering Spatial, Object, Goal, and LIBERO-10 under five perturbations: position (\texttt{swap}), object appearance (\texttt{object}), language (\texttt{lan}), task (\texttt{task}), and environment (\texttt{env}).
Each iteration collects on-policy rollouts from a pool of 50 generated initial states per task-perturbation pair, with success-based early stopping and supplemental attempts for low-success groups.
For \Base{} on LIBERO-PRO, we sample action and VQA batches at a ratio of $6{:}1$, giving $\rho=6/7$, and set $\lambda_a=1.0$ and $\lambda_v=0.1$.
We evaluate each checkpoint on 50 \textbf{held-out} initial states per task and perturbation, totaling 10,000 evaluation episodes, and report mean SR. 
For real-world evaluation, we use the AGIBOT G2 robot for four retail tasks: Mixed Picking, Same-Category Picking, Same-Brand Picking, and Hook Restocking, with 36, 60, 48, and 18 trials, respectively. 
We run three improvement iterations for both RFT and \Method{} and report their final-checkpoint performance alongside the initial baseline.
We report instruction-following rate (IFR), the fraction of trials in which the robot pursues the instructed goal, \emph{e.g.}, approaches the specified target object, and task success rate (SR), the fraction that fully complete the task. Appendix B details the configurations.

\makeatletter
\setlength{\@dblfptop}{0pt}
\makeatother
\begin{table*}[!t]
    \centering
    \caption{Ablation studies of the first improvement iteration with \Base{} on LIBERO-PRO under position and task perturbations.
    \emph{caption VQA} replaces corrective VQA annotations on failed trajectories with image-captioning VQA on the same images.
    \emph{success VQA} uses post-hoc VQA annotations of successful trajectories for target-object bounding boxes, contact points, and motion traces.}
    \label{tab:ablation}
    \setlength{\tabcolsep}{5pt}
    \renewcommand{\arraystretch}{1.15}
    \resizebox{0.8\linewidth}{!}{%
    \begin{tabular}{l ccccc ccccc}
        \toprule
        & \multicolumn{5}{c}{Position Perturbation (Swap) (\%)}
        & \multicolumn{5}{c}{Task Perturbation (Task) (\%)} \\
        \cmidrule(lr){2-6} \cmidrule(lr){7-11}
        Method
        & Spatial & Object & Goal & LIBERO-10 & Avg.
        & Spatial & Object & Goal & LIBERO-10 & Avg. \\
        \midrule
        w/o relabel
        & 46.00 & 48.20 & \textbf{21.00} & \textbf{6.00} & 30.30
        & \textbf{79.40} & 32.00 & \textbf{35.20} & 5.20 & 37.95 \\
        w/o VQA
        & 39.60 & 31.20 & 20.00 & 5.80 & 24.15
        & 69.60 & 25.00 & 31.60 & 6.80 & 33.25 \\
        caption VQA
        & 44.60 & 43.20 & 14.80 & 2.00 & 26.15
        & 72.60 & 29.20 & 26.40 & \textbf{8.60} & 34.20 \\
        success VQA
        & 46.00 & 42.00 & 16.60 & 3.00 & 26.90
        & 73.20 & 30.60 & 28.40 & 4.80 & 34.25 \\
        \textbf{ReViSE}
        & \textbf{50.00} & \textbf{49.80} & 18.80 & 5.20 & \textbf{30.95}
        & 78.20 & \textbf{33.80} & 34.20 & 8.00 & \textbf{38.55} \\
        \bottomrule
    \end{tabular}}
    \vspace{-1em}
\end{table*}

\begin{figure}[t]
    \centering
    \includegraphics[width=\columnwidth]{
        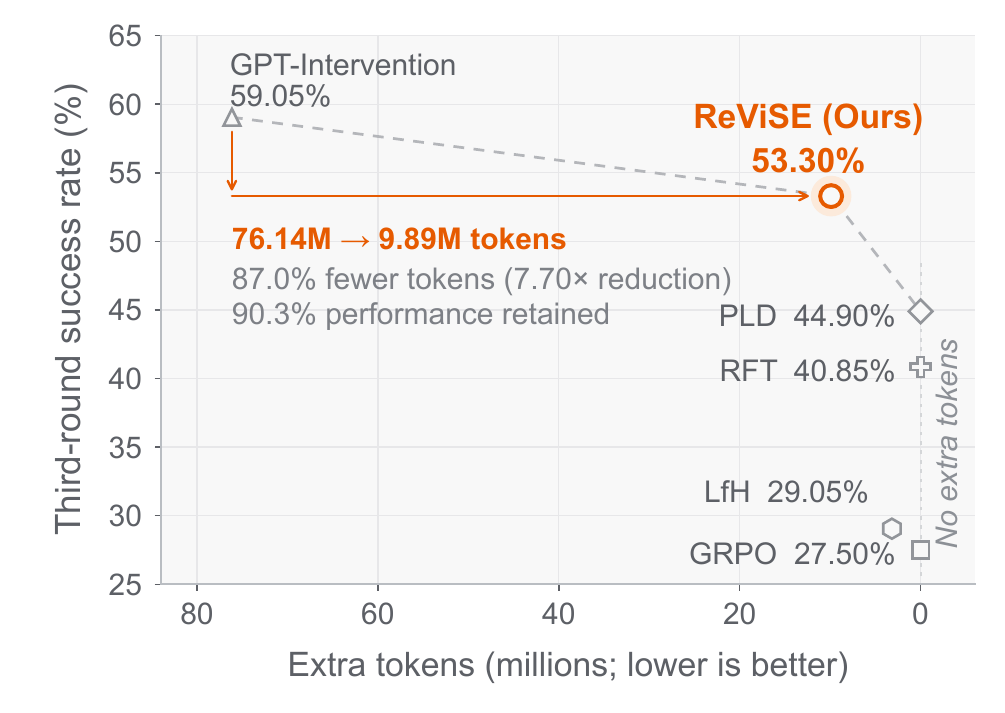
    }
    \caption{Third-round success rates versus additional token consumption with \Base{} on LIBERO-PRO under task perturbations, with dashed lines connecting Pareto-optimal methods.}
    \vspace{-1.5em}
    \label{fig:token_tradeoff}
\end{figure}

\subsection{Performance on LIBERO-PRO}
\noindent\textbf{\Method{} achieves state-of-the-art performance and delays the performance plateau.}
\Cref{fig:task_comparison} compares \Method{} with GRPO~\cite{shao2024deepseekmath,liu2025rlgeneralization}, LfH~\cite{xu2026lfh}, RFT~\cite{yuan2023scaling, zhou2024soar, bousmalis2023robocat}, and PLD~\cite{xiao2025pld} under task perturbations at matched reported rollout budgets. Appendix E details the implementation of baseline methods.
After three iterations, \Method{} achieves the highest SR among these post-training methods with both backbones: $53.30\%$ with \Base{} and $36.75\%$ with $\pi_{0.5}$, exceeding the strongest baseline, PLD, by $8.40$ and $5.60$ pp, respectively.
\Method{} maintains substantial gains in later iterations, when baseline improvements diminish. From 20,000 to 30,000 rollout steps, \Method{} improves by $7.05$ pp with \Base{} and $3.60$ pp with $\pi_{0.5}$, larger than the final-iteration gain of any baseline.
These results suggest that corrective visual supervision and hindsight relabeling help \Method{} overcome the performance plateau associated with training exclusively on success trajectories.

\noindent\textbf{\Method{} improves consistently across iterations and perturbations.}
As shown in Fig.~1 in Appendix~A, the mean SR across five perturbation types increases from $19.57\%$ to $45.43\%$, $51.51\%$, and $56.21\%$ over three iterations with \Base{}, and from $37.98\%$ to $47.05\%$, $52.97\%$, and $56.60\%$ with $\pi_{0.5}$. All five conditions improve at every iteration for both backbones. With \Base{}, task-perturbation success rises from $12.70\%$ to $53.30\%$, an absolute gain of $40.60$ percentage points (pp), while position and environment perturbations improve by $35.25$ and $30.30$ pp, respectively. Despite its stronger initial performance on object and language perturbations, $\pi_{0.5}$ also benefits from corrective supervision: success under position, task, and environment perturbations increases by $16.10$, $17.87$, and $24.87$ pp, respectively. These results show sustained improvement across backbones and across changes in object configurations, appearance, instructions, tasks, and environments.

\noindent\textbf{\Method{} strikes a balance between efficiency and performance.}
\Cref{fig:token_tradeoff} illustrates that
\Method{} reaches $53.30\%$ success using $9.89$M tokens, compared with $59.05\%$ for GPT-Intervention using $76.14$M tokens over three rounds.
Thus, \Method{} reduces token consumption by $87.0\%$ ($7.70\times$) while retaining $90.3\%$ SR of GPT-Intervention.
It also outperforms PLD and RFT, which require no additional tokens, by $8.40$ and $12.45$ pp, respectively, placing it on the observed Pareto frontier.
By turning offline corrective VQA into policy updates, \Method{} obtains substantial performance gains with moderate annotation costs and avoids repeated online queries for trajectory correction.

\subsection{Performance in the Real World}
\noindent\textbf{\Method{} improves both instruction following and manipulation reliability.}
\Cref{tab:real_world_performance} shows that \Method{} achieves $70.99\%$ IFR and $51.85\%$ SR, improving both metrics over RFT and exceeding its SR by $11.73$ pp.
In Same-Brand Picking, \Method{} achieves $77.08\%$ IFR, exceeding RFT's $47.92\%$ and supporting improved instruction-conditioned target selection.
Hook Restocking further tests precise interaction, requiring the robot to align a bag hole with a hook tip. 
On this task, \Method{}'s conditional success probability $P(\mathrm{success}\mid\mathrm{follow})$, computed as SR/IFR, reaches $41.67\%$, exceeding $12.50\%$ for the initial baseline and $27.27\%$ for RFT.
Thus, improvement extends to successful execution among trials that follow the instruction. 
This supports the effectiveness of interaction-oriented VQA, which computes motion direction for alignment by grounding bag hole and hook tip, in helping VLA perform precise manipulation.

\begin{figure*}[t]
  \centering
  \includegraphics[width=\linewidth]{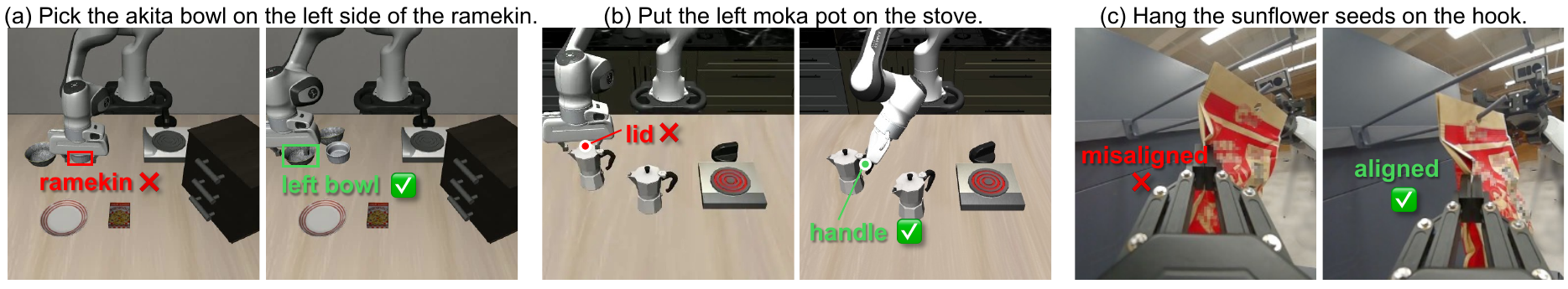}
  \caption{Qualitative comparison of w/o VQA (left) and \Method{} (right) in representative cases: (a) target grounding, (b) grasp-point selection, and (c) approach direction and alignment. (a) and (b) show LIBERO test cases, and (c) shows a real-world test case.}
  \label{fig:case_study}
  \vspace{-1em}
\end{figure*}

\subsection{Ablation Studies}
\noindent\textbf{Corrective VQA drives improvement, with additional gains from hindsight relabeling.}
In \cref{tab:ablation}, removing VQA leads to average SR decreases of $6.80$ and $5.30$ percentage points (pp) under position and task perturbations, respectively.
The Object and Spatial subsets exhibit the largest decreases under position perturbations ($18.60$ and $10.40$ pp, respectively), possibly because removing target-localization and object-description supervision heavily weakens object identification and spatial reasoning.
\Cref{fig:case_study} shows that corrective VQA co-training in \Method{} improves both target identification and interaction precision (grasp-point selection, approach direction, and alignment).
Removing relabeling leads to average SR decreases of $0.65$ and $0.60$ pp under position and task perturbations, respectively, with the largest drops on position-perturbed Spatial ($4.00$ pp) and task-perturbed LIBERO-10 ($2.80$ pp). This pattern may arise because relabeling recovers additional action supervision from completed alternative behaviors that helps the policy handle spatially ambiguous scenes and execute longer task sequences.
Together, corrective VQA contributes larger gains, while hindsight relabeling provides smaller additional improvements that vary across suites.

\suppressfloats[t]
\begin{figure}[t]
    \centering
    \includegraphics[width=\columnwidth]{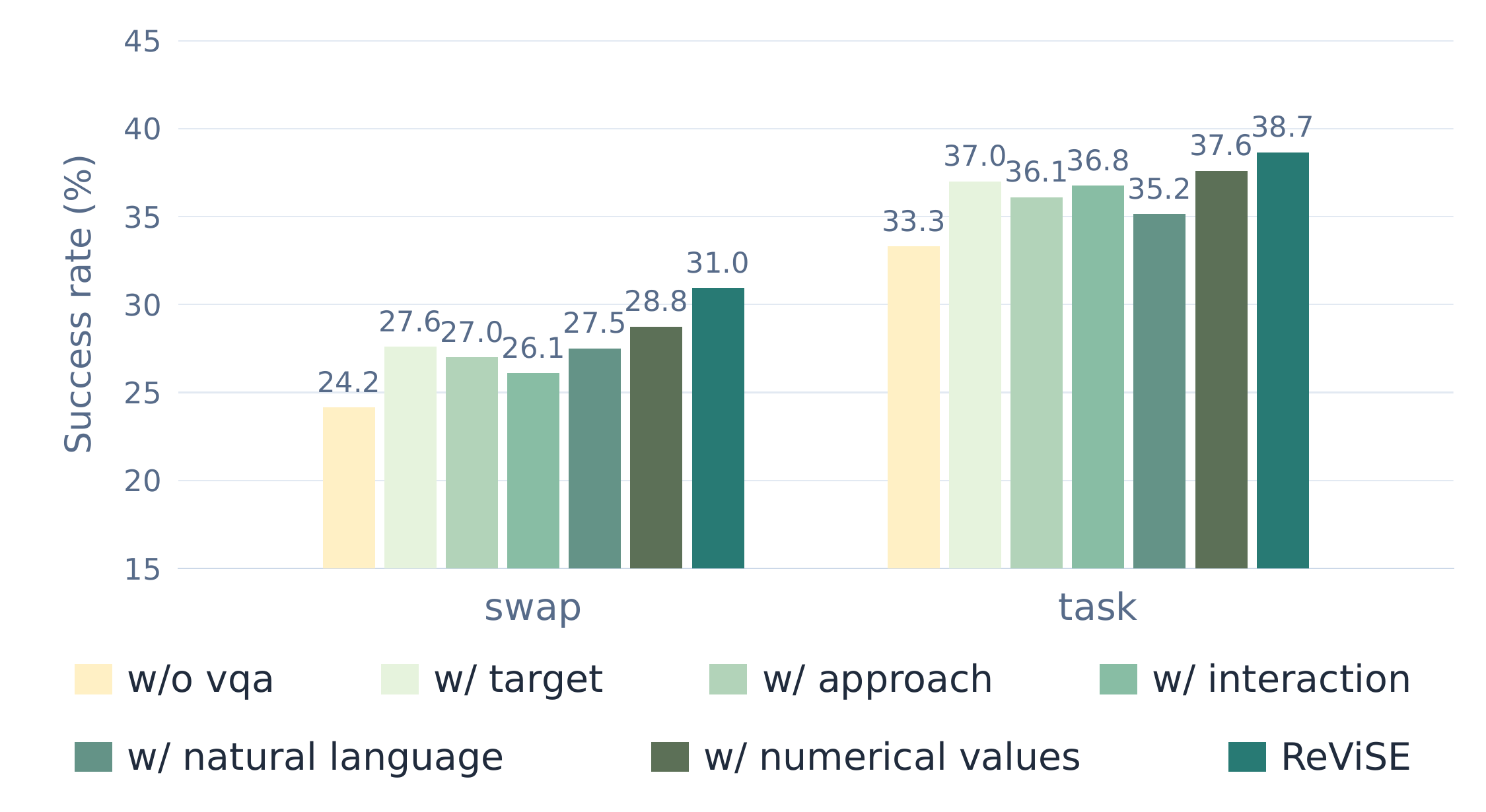}
    \caption{Ablations of the first improvement iteration with \Base{} on the swap and task evaluations.
    \emph{w/ target}, \emph{w/ approach}, and \emph{w/ interaction}
    directly annotate only target, approach, and interaction guidance, respectively, bypassing failure diagnosis and guidance-dimension routing.
    \emph{w/ numerical values} and \emph{w/ natural language}
    use only the corresponding VQA modality.}
    \label{fig:cotrain_success_rate}
    \vspace{-1.5em}
\end{figure}

\noindent\textbf{Failure-conditioned corrective VQA exceeds general VQA co-training.}
In \cref{tab:ablation}, \Method{} exceeds image-captioning VQA on the same failed-rollout images by $4.80/4.35$ pp under position/task perturbations, and post-hoc VQA paired with successful trajectories by $4.05/4.30$ pp. 
These results suggest that specifying corrections for the original instruction provides greater benefits than describing failed scenes or annotating demonstrated successful behavior, extending beyond general VQA co-training.

\noindent\textbf{Failure diagnosis integrates three guidance dimensions effectively.}
In \cref{fig:cotrain_success_rate}, the full pipeline achieves $31.0/38.7\%$ SR under position/task perturbations, exceeding direct annotation of target, approach, or interaction guidance alone by $3.4$--$4.9$ pp under position perturbations and $1.7$--$2.6$ pp under task perturbations. Failure diagnosis can route supervision to the relevant dimensions at each task phase, helping address different errors with complementary guidance.

\noindent\textbf{Numerical-value and natural-language modalities of corrective VQA are complementary.}
As shown in \cref{fig:cotrain_success_rate}, using only natural-language answers yields $27.5/35.2\%$ SR under position/task perturbations, while using only numerical-value answers yields $28.8/37.6\%$. Combining the two VQA modalities improves SR to $31.0/38.7\%$.
These results suggest that the two modalities of corrective VQA provide complementary information and jointly improve policy performance.
For example, in target guidance, coordinates specify the target's absolute image-plane location, while natural language identifies it through descriptions of shape, color, and relative spatial relations, complementing coordinate-based localization.

\section{Conclusion}
\label{sec:conclusion}

We presented \Method{}, an iterative policy improvement framework that integrates failure-driven corrective visual supervision with action learning for implicit correction.
Experiments on LIBERO-PRO and real-world retail tasks demonstrate that \Method{} improves instruction following and task success over self-improvement methods, while  achieving a favorable performance-efficiency trade-off compared with GPT-intervention.
These results support offline visual correction as a practical way to learn from failures and enabling large-scale autonomous improvement without corrective action demonstrations.

\noindent\textbf{Limitations.}
Our 2D corrective VQA lacks explicit depth or 6D pose supervision and cannot alone fully specify 3D motion constraints.
In addition, representation-level correction may also affect action prediction less directly than action supervision, potentially limiting the performance ceiling relative to expert-supervised methods such as DAgger~\cite{ross2011dagger}.
Future work could incorporate depth, multi-view observations, and robot kinematics into corrective VQA, and study how representation updates influence actions to improve correction efficiency and performance.


\section*{LLM Usage Statement}
We used OpenAI's GPT models for language polishing and reviewer-style feedback on the manuscript.
OpenAI Codex assisted with code development; the resulting code was manually reviewed and tested.
As described in the Method section, OpenAI's GPT-6.1 Sol was used for rollout outcome assessment and failure diagnosis, corrective VQA annotation and filtering, and hindsight instruction relabeling.
GPT models also assisted in writing Python plotting code. Schematic illustrations were not AI-generated.
The authors take full responsibility for all submitted content, including AI-assisted text, code, and annotations.

{
    \small
    \bibliographystyle{ieeenat_fullname}
    \bibliography{main}
}

\clearpage
\setcounter{page}{1}
\maketitlesupplementary
\appendix
\makeatletter
\@addtoreset{figure}{section}
\@addtoreset{table}{section}
\renewcommand{\thefigure}{\Alph{section}\arabic{figure}}
\renewcommand{\thetable}{\Alph{section}\arabic{table}}
\renewcommand{\theHfigure}{\Alph{section}.\arabic{figure}}
\renewcommand{\theHtable}{\Alph{section}.\arabic{table}}
\makeatother
\section{Additional Results} 

\subsection{Robustness and Plateau on LIBERO-PRO}
\begin{figure*}[!b]
    \centering
    \includegraphics[width=\textwidth]
        {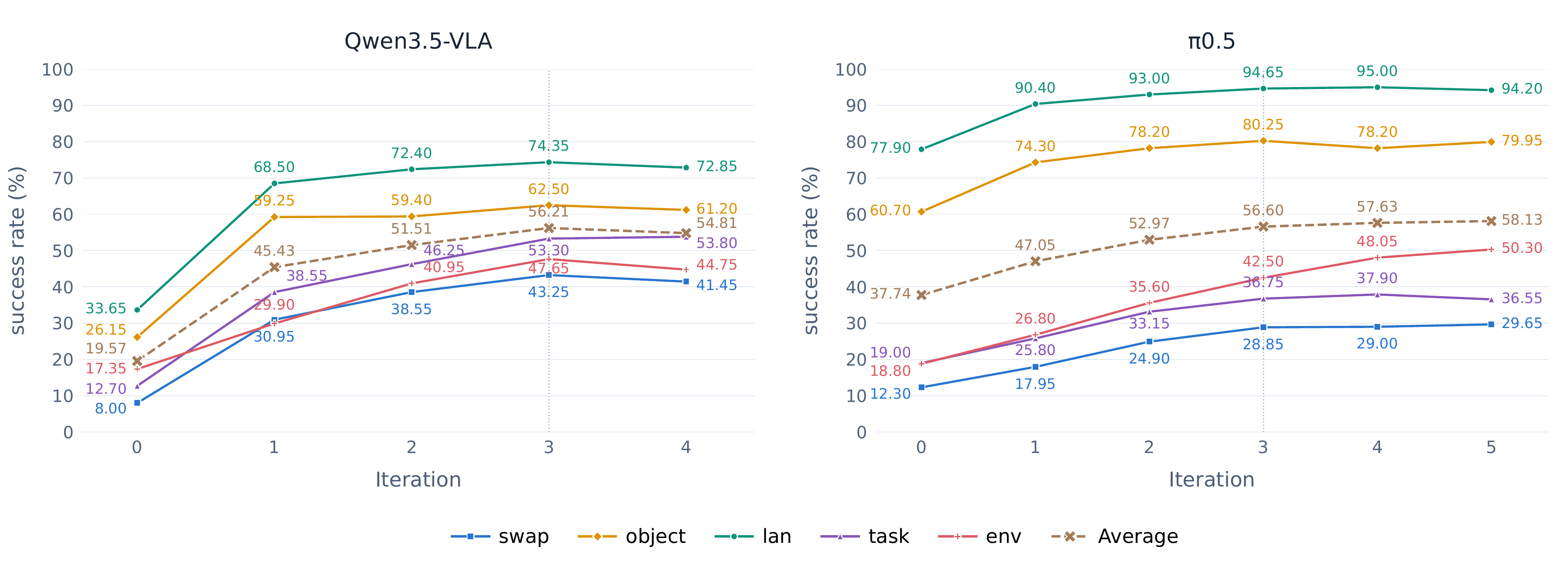}
    \caption{Success rates across iterations under five perturbation
    types over four improvement iterations with Qwen3.5-VLA (left)
    and five with $\pi_{0.5}$ (right).
    Iteration 0 denotes the initial policy before post-training.
    Dashed lines denote the mean success rate across all five
    perturbation types. Vertical dotted lines mark the three-iteration
    budget used in the main paper.}
    \label{fig:perturbation_baseline_comparison}
\end{figure*}

\Cref{fig:perturbation_baseline_comparison} reports the success rate (SR) of \Method{} on LIBERO-PRO over four improvement iterations with \Base{} (left) and five with $\pi_{0.5}$ (right), extending beyond the three-iteration budget used in the main paper.
Iteration 0 denotes the initial policy before post-training.
The colored solid curves correspond to position (\texttt{swap}), object appearance (\texttt{object}), language (\texttt{lan}), task (\texttt{task}), and environment (\texttt{env}) perturbations. The dashed curves show the mean SR across these five conditions.
All five conditions improve at every iteration through iteration 3 with both backbones, indicating that the gains extend across perturbation types.

With \Base{}, mean SR rises from $19.57\%$ to $56.21\%$ over three iterations ($+36.64$ percentage points, pp), with the largest gains under language ($+40.70$ pp) and task ($+40.60$ pp) perturbations.
With $\pi_{0.5}$, mean SR increases from $37.74\%$ to $56.60\%$ ($+18.86$ pp), led by environment perturbations ($+23.70$ pp), while object and language SRs reach $80.25\%$ and $94.65\%$ despite their stronger starting points.
Both backbones gain most in the first iteration, while iteration 3 still adds $4.70$ and $3.63$ pp in mean SR, respectively.

Further iterations show diminishing returns under the current training and evaluation setting.
With \Base{}, mean SR peaks at iteration 3 and decreases to $54.81\%$ at iteration 4 ($-1.40$ pp). Task SR increases by only $0.50$ pp, while the other four conditions decline.
With $\pi_{0.5}$, mean SR reaches $57.63\%$ and $58.13\%$ at iterations 4 and 5, adding $1.03$ and $0.50$ pp, respectively.
From iteration 3 to 5, position, object, language, and task SRs change by at most $0.80$ pp in absolute terms, whereas environment SR continues improving from $42.50\%$ to $50.30\%$.
These trends suggest an overall performance plateau, with residual gains concentrated in environment perturbations for $\pi_{0.5}$.

\subsection{Visual Attention during Action Prediction}
\label{app:attn_map}

\begin{figure*}[t]
    \centering
    \includegraphics[width=\textwidth]{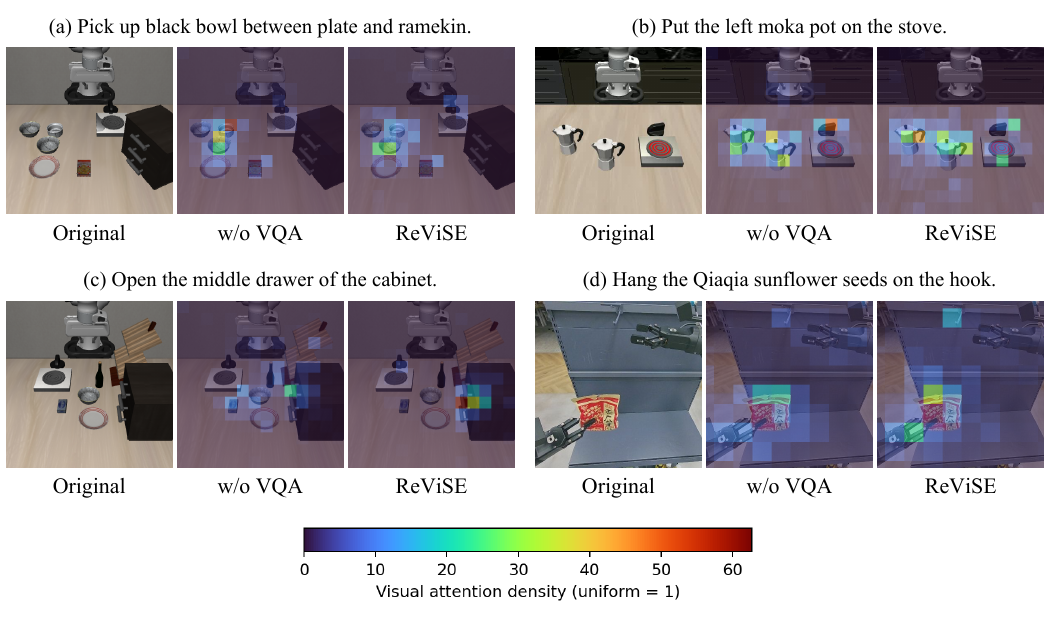}
    \caption{Additional attention-map comparisons during action prediction.}
    \label{fig:additional_attn_map}
\end{figure*}

Extending the pilot study in Sec.~3.2 of the main paper, we examine how corrective VQA co-training changes the shared VLM backbone's visual attention during action prediction.
The goal is to understand whether the learned representations help the VLA focus on the instructed target object, relevant interaction points, and regions along the intended approach path.
We visualize attention on LIBERO-PRO manipulation cases and real-world Hook Restocking cases in \cref{fig:additional_attn_map}.
Using the camera observations and instruction supplied for action prediction, without an added VQA question, we average attention from instruction tokens over all heads and backbone layers 12, 16, and 20.
We retain visual-token scores, normalize them so uniform visual attention has density 1, and overlay the resulting maps on the RGB observations. Color intensity is interpreted within each comparison rather than across tasks.

Compared with w/o VQA, \Method{} emphasizes the instructed bowl in (a) and the drawer handle in (c), with less attention to distractors.
In (b), attention covers pot handles and the destination stove, without exclusively selecting the left pot. In (d), it highlights the hook, upper package region, and gripper contact relevant to hanging.
Together with the pilot study, these observations suggest that corrective VQA co-training can redirect the backbone's attention toward visual cues relevant to action prediction.

\subsection{Grounding-Action Consistency}
\label{app:consistency}

Building on the attention analysis in Sec.~\ref{app:attn_map}, we examine whether changes in the shared VLM representations are reflected in action prediction.
We evaluate \Base{} on the LIBERO-PRO~\cite{zhou2026liberopro} task-perturbation set across Spatial, Object, Goal, and LIBERO-10.
For each of the 40 tasks in each perturbation condition, we evaluate 50 held-out initial states, for 2,000 episodes per perturbation and 10,000 episodes across the five perturbation types. Rollout scenes do not overlap with the test scenes.
At each reached interaction stage, we compare a VLM-predicted target box with the object subsequently manipulated from the same state. 
VLM accuracy measures correct target grounding at an IoU above $0.3$, while VLA accuracy measures interaction with a valid target.
Follow measures grounding--action consistency: the fraction of stages in which the object manipulated under the action expert's predictions matches the shared VLM backbone's instruction-conditioned target, identified as the visible instance uniquely best matched by the predicted box at the same IoU threshold.
Instruction SR measures completion of the instructed goals.

\begin{figure*}[t]
    \centering
    \includegraphics[width=0.8\textwidth]{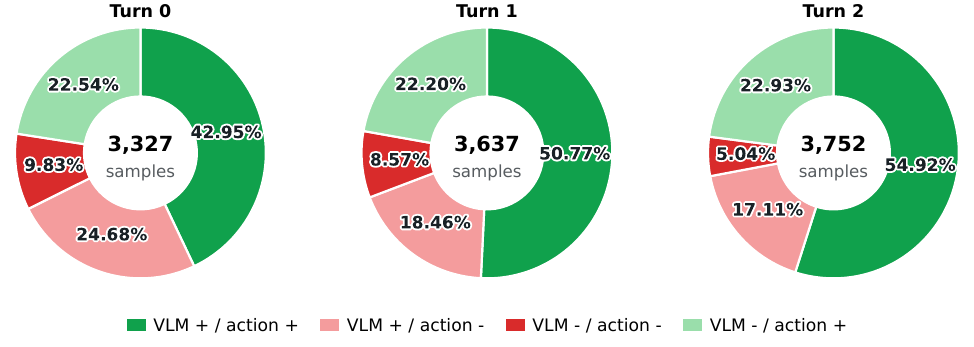}
    \caption{Joint grounding--action correctness across Turns 1--3.
    $+$ denotes correct and $-$ denotes incorrect. Green denotes correct actions and red denotes incorrect actions.
    Central counts denote the evaluated interaction stages.}
    \label{fig:consistency_pies}
\end{figure*}

\cref{tab:consistency} shows that grounding capability of VLM backbone improves across Turns 1--3, with VLM accuracy rising from $67.63\%$ to $72.03\%$ and mean GT IoU from $0.6127$ to $0.6945$.
Grounding--action consistency and task execution improve together: Follow increases from $42.98\%$ to $53.76\%$, VLA accuracy from $65.49\%$ to $77.85\%$, and instruction SR from $37.10\%$ to $50.80\%$.
\Cref{fig:consistency_pies} shows the joint grounding--action correctness results corresponding to the aggregate metrics in \cref{tab:consistency}.
The action expert agrees with the VLM backbone's correctness status more often when the VLM is correct than when it is incorrect: $P(\mathrm{action}+\mid\mathrm{VLM}+)$ is $63.51\%$, $73.34\%$, and $76.25\%$ for Turns 1--3, respectively, compared with $P(\mathrm{action}-\mid\mathrm{VLM}-)$ of $30.37\%$, $27.85\%$, and $18.02\%$.
Together with the attention analysis and the main paper's ablations, the concurrent gains in target grounding, object-level agreement, and task execution support the proposed mechanism: corrective VQA refines the shared backbone representations consumed by the action expert, allowing visual supervision to influence action prediction indirectly.
These diagnostics provide supporting evidence rather than a causal isolation of this pathway, since the action data and evaluated interaction stages also change across turns.

\begin{table}[t]
    \centering
    \caption{Consistency on LIBERO-PRO task perturbations.}
    \label{tab:consistency}
    \resizebox{\columnwidth}{!}{%
    \begin{tabular}{@{}l*{5}{c}@{}}
        \toprule
        Turn
        & \shortstack{VLA acc.\\(\%)}
        & \shortstack{VLM acc.\\(\%)}
        & \shortstack{Follow\\(\%)}
        & \shortstack{Mean\\GT IoU}
        & \shortstack{Instruction\\SR (\%)} \\
        \midrule
        Turn 1
        & 65.49 & 67.63 & 42.98 & 0.6127
        & 37.10 \\
        Turn 2
        & 72.97 & 69.23 & 49.52 & 0.6567
        & 44.55 \\
        Turn 3
        & \textbf{77.85} & \textbf{72.03} & \textbf{53.76} & \textbf{0.6945}
        & \textbf{50.80} \\
        \bottomrule
    \end{tabular}%
    }
\end{table}

\begin{table*}[b]
    \centering
    \caption{VLM assessment, relabeling and annotation accuracy against human references on real-world store-task rollouts.}
    \label{tab:model_accuracy}
    \resizebox{\textwidth}{!}{%
        \begin{tabular}{lccccccc}
            \toprule
            Model
            & \shortstack{Assessment\\Accuracy $\uparrow$}
            & \shortstack{Target\\Accuracy $\uparrow$}
            & \shortstack{Interaction\\Accuracy $\uparrow$}
            & \shortstack{Approach\\Accuracy $\uparrow$}
            & \shortstack{Relabel\\Accuracy $\uparrow$}
            & \shortstack{Average\\Accuracy $\uparrow$}
            & \shortstack{Average\\Time (s) $\downarrow$} \\
            \midrule
            \texttt{gpt-6.1-sol}
            & \textbf{0.9250} & \textbf{0.8228} & \textbf{0.8291}
            & \textbf{0.7215} & \textbf{0.6519}
            & \textbf{0.7901} & 15.068 \\
            \texttt{qwen3.8-max}
            & 0.8600 & 0.8165 & 0.7911
            & 0.7152 & 0.5443 & 0.7454 & 21.864 \\
            \texttt{doubao-seed-2-1-pro-26091}
            & 0.8900 & 0.7911 & 0.8165
            & 0.6962 & 0.6392 & 0.7666 & 46.671 \\
            \texttt{qwen3.7-plus}
            & 0.8250 & 0.7911 & 0.7911
            & 0.6772 & 0.5506 & 0.7270 & 11.123 \\
            \texttt{gemini-3.8-flash}
            & 0.8300 & 0.7722 & \textbf{0.8291}
            & 0.6519 & 0.5949 & 0.7356 & \textbf{7.169} \\
            \bottomrule
        \end{tabular}%
    }
\end{table*}

\subsection{VLM Annotation Accuracy} 
\label{app:vlm_annotation_accuracy}
We compare five frontier VLMs against human annotations on real-world store-task rollouts to evaluate the reliability of rollout assessment, corrective VQA annotation, and hindsight instruction relabeling.
We evaluate five VLMs on a human-annotated rollout set from real-world store tasks (\cref{tab:model_accuracy}).
The set contains 200 rollouts (42 successful, 158 failed). Assessment Accuracy requires agreement with human outcome labels and, for failures, categories (goal mismatch or execution failure).
On failed rollouts, Target and Interaction Accuracy require box IoU $>0.7$ and point Euclidean error $\leq50$, respectively, with coordinates normalized to $[0,1000]$.
Approach Accuracy requires mean/max corresponding-point Euclidean errors $\leq50/100$ after resampling both traces to 20 equally spaced arc-length points in start-to-end order.
Relabel Accuracy is the fraction of relabeled instructions judged by humans to accurately describe completed rollout behaviors.
Average Accuracy is the unweighted mean of the five unrounded accuracies, rounded to four decimals; Average Time is the mean request-to-response latency.

\texttt{gpt-6.1-sol} achieves the highest average accuracy of $79.01\%$ and leads in assessment, target grounding, approach guidance, and instruction relabeling. \texttt{gemini-3.8-flash} ties for the highest interaction accuracy ($0.8291$) and is fastest at $7.169$ s. Compared with the next-highest average score from \texttt{doubao-seed-2-1-pro} ($76.66\%$), \texttt{gpt-6.1-sol} scores $2.35$ percentage points higher while taking less time ($15.068$ s versus $46.671$ s).
The human evaluation provides empirical support for the reliability of frontier-VLM outcome assessment, corrective visual guidance, and instruction relabeling in our framework.
Based on its strongest average accuracy among the five evaluated models, we select \texttt{gpt-6.1-sol} for assessment, corrective VQA annotation, and instruction relabeling throughout the pipeline.

\onecolumn
\section{Setup of Retail Store Task} 
\label{app:real_world_setting}
\subsection{Picking and Restocking Benchmarks}
Table~\ref{tab:retail_picking_cases} lists the instructions and scene arrangements for the four real-world retail tasks.
Mixed Picking contains two groups with six instructions each. Same-Category Picking contains tea, milk, and cookie groups with seven, seven, and six instructions. Same-Brand Picking contains chip, gum, and instant-noodle groups with six, five, and five instructions.
Each picking instruction requests one item and is evaluated in three scene arrangements, yielding 36, 60, and 48 trials, respectively.
Products are placed within either arm's reach with their fronts facing the robot, and their positions are randomized between pickups.
Hook Restocking contains two groups of three packaged food items, each shown in three scene arrangements, yielding 18 trials.
Each instruction asks the robot to use its left arm to hang the specified item on the hook.

\begingroup
\ifdefined\nolinenumbers\nolinenumbers\fi
\small
\setlength{\tabcolsep}{3pt}
\setlength{\arrayrulewidth}{0.3pt}
\arrayrulecolor{black!25}
\setlength{\LTleft}{\fill}
\setlength{\LTright}{\fill}
\setlength{\LTcapwidth}{\textwidth}
\newlength{\pickingtablewidth}
\setlength{\pickingtablewidth}{\dimexpr\textwidth-8\tabcolsep-5\arrayrulewidth\relax}
\newcommand{\pickingcell}[2]{\parbox[c]{#1\pickingtablewidth}{\centering #2}}
\newcommand{\pickingscenes}[1]{\pickingcell{0.36}{%
\begin{tabular}{@{}l@{\hspace{4pt}}c@{}}
\noalign{\vskip 3pt}
Scene 1: & \raisebox{\dimexpr-0.5\height+0.5ex\relax}{\includegraphics[width=\dimexpr\linewidth-38pt\relax]{fig/test_case/#1_scene1.jpg}} \\\noalign{\vskip 3pt}
Scene 2: & \raisebox{\dimexpr-0.5\height+0.5ex\relax}{\includegraphics[width=\dimexpr\linewidth-38pt\relax]{fig/test_case/#1_scene2.jpg}} \\\noalign{\vskip 3pt}
Scene 3: & \raisebox{\dimexpr-0.5\height+0.5ex\relax}{\includegraphics[width=\dimexpr\linewidth-38pt\relax]{fig/test_case/#1_scene3.jpg}} \\\noalign{\vskip 3pt}
\end{tabular}}}
\newcommand{\hookscenes}[1]{\pickingcell{0.36}{%
\setlength{\tabcolsep}{2pt}%
\begin{tabular}{@{}c@{\hspace{4pt}}c@{\hspace{4pt}}c@{}}
\noalign{\vskip 3pt}
\includegraphics[width=\dimexpr(\linewidth-8pt)/3\relax]{fig/test_case/#1_scene1.jpg} &
\includegraphics[width=\dimexpr(\linewidth-8pt)/3\relax]{fig/test_case/#1_scene2.jpg} &
\includegraphics[width=\dimexpr(\linewidth-8pt)/3\relax]{fig/test_case/#1_scene3.jpg} \\
Scene 1 & Scene 2 & Scene 3 \\\noalign{\vskip 3pt}
\end{tabular}}}
\renewcommand{\arraystretch}{1.08}
\begin{longtable}{|c|c|c|c|}
\caption{Real-world retail benchmark instructions and scene arrangements.
Each group shares three scene images across its listed instructions.}
\label{tab:retail_picking_cases}\\
\hline
\rowcolor{black!4}\textbf{Category} & \textbf{Task} & \textbf{Scene} & \textbf{Instruction} \\ \hline
\endfirsthead
\caption[]{Real-world retail benchmark instructions and scene arrangements (continued).}\\
\hline
\rowcolor{black!4}\textbf{Category} & \textbf{Task} & \textbf{Scene} & \textbf{Instruction} \\ \hline
\endhead
\multicolumn{4}{r}{\footnotesize Continued on the next page.}\\
\endfoot
\endlastfoot
\pickingcell{0.10}{Mixed Picking} &
\pickingcell{0.08}{Group 1} &
\pickingscenes{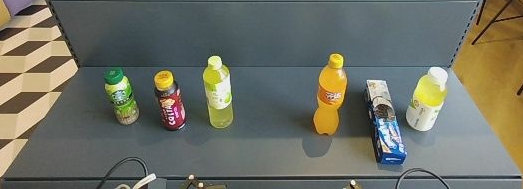} &
\parbox[c]{0.46\pickingtablewidth}{\begin{tabular}{@{}>{\raggedright\arraybackslash}p{\linewidth}@{}}
\strut Complete shelf pickup, target quantity is 1, item is the Pomelo Complex Flavor Vitamin Water\strut \\[3pt]
\hline
\strut Complete shelf pickup, target quantity is 1, item is the Oreo Birthday Cake Flavor\strut \\[3pt]
\hline
\strut Complete shelf pickup, target quantity is 1, item is the Fanta Orange Soda\strut \\[3pt]
\hline
\strut Complete shelf pickup, target quantity is 1, item is the Costa Coffee Pure Extract Americano\strut \\[3pt]
\hline
\strut Complete shelf pickup, target quantity is 1, item is the Uni-President Guo Yang Pomelo Love\strut \\[3pt]
\hline
\strut Complete shelf pickup, target quantity is 1, item is the Starbucks Jasmine Latte\strut \\[3pt]
\end{tabular}}
\\ \hline

\pickingcell{0.10}{Mixed Picking} &
\pickingcell{0.08}{Group 2} &
\pickingscenes{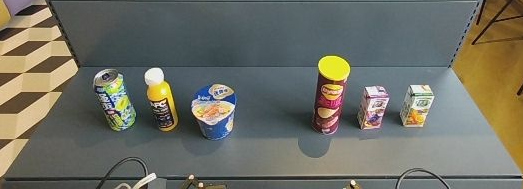} &
\parbox[c]{0.46\pickingtablewidth}{\begin{tabular}{@{}>{\raggedright\arraybackslash}p{\linewidth}@{}}
\strut Complete shelf pickup, target quantity is 1, item is the Yasai Seikatsu Grape Flavor\strut \\[3pt]
\hline
\strut Complete shelf pickup, target quantity is 1, item is the Lay's Black Pepper Steak Flavor Bucket Chips\strut \\[3pt]
\hline
\strut Complete shelf pickup, target quantity is 1, item is the NFC Orange Juice\strut \\[3pt]
\hline
\strut Complete shelf pickup, target quantity is 1, item is the Master Kong Shrimp and Fish Cake Noodles\strut \\[3pt]
\hline
\strut Complete shelf pickup, target quantity is 1, item is the RIO Strong Green Plum Flavor\strut \\[3pt]
\hline
\strut Complete shelf pickup, target quantity is 1, item is the Yasai Seikatsu Orange Flavor\strut \\[3pt]
\end{tabular}}
\\ \hline

\pagebreak

\pickingcell{0.10}{Same-Category Picking} &
\pickingcell{0.08}{Tea} &
\pickingscenes{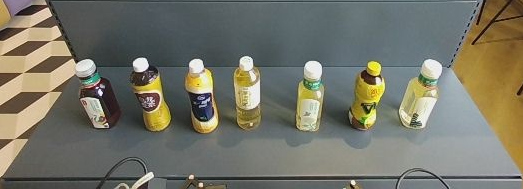} &
\parbox[c]{0.46\pickingtablewidth}{\begin{tabular}{@{}>{\raggedright\arraybackslash}p{\linewidth}@{}}
\strut Complete shelf pickup, target quantity is 1, item is the Assam Original Milk Tea\strut \\[3pt]
\hline
\strut Complete shelf pickup, target quantity is 1, item is the Oolong Barley Tea\strut \\[3pt]
\hline
\strut Complete shelf pickup, target quantity is 1, item is the Vitasoy Lemon Tea\strut \\[3pt]
\hline
\strut Complete shelf pickup, target quantity is 1, item is the Dongfang Shuye Jasmine Tea\strut \\[3pt]
\hline
\strut Complete shelf pickup, target quantity is 1, item is the Dongfang Shuye Green Citrus Puer Tea\strut \\[3pt]
\hline
\strut Complete shelf pickup, target quantity is 1, item is the Dongfang Shuye Green Tea\strut \\[3pt]
\hline
\strut Complete shelf pickup, target quantity is 1, item is the Master Kong Jasmine Tea\strut \\[3pt]
\end{tabular}}
\\ \hline

\pickingcell{0.10}{Same-Category Picking} &
\pickingcell{0.08}{Milk} &
\pickingscenes{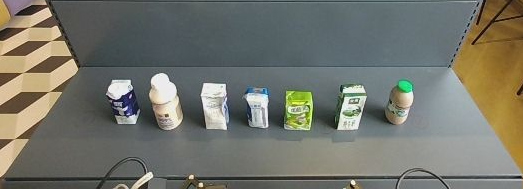} &
\parbox[c]{0.46\pickingtablewidth}{\begin{tabular}{@{}>{\raggedright\arraybackslash}p{\linewidth}@{}}
\strut Complete shelf pickup, target quantity is 1, item is the Telunsu Pure Milk\strut \\[3pt]
\hline
\strut Complete shelf pickup, target quantity is 1, item is the Original Flavor You Suan Ru\strut \\[3pt]
\hline
\strut Complete shelf pickup, target quantity is 1, item is the Bright Youjia Pure Milk with Dream Cap\strut \\[3pt]
\hline
\strut Complete shelf pickup, target quantity is 1, item is the You Yi C Active Lactobacillus Drink\strut \\[3pt]
\hline
\strut Complete shelf pickup, target quantity is 1, item is the Satine Pure Milk\strut \\[3pt]
\hline
\strut Complete shelf pickup, target quantity is 1, item is the Li Ziyuan Chocolate Flavor\strut \\[3pt]
\hline
\strut Complete shelf pickup, target quantity is 1, item is the Original Flavor Anmuxi\strut \\[3pt]
\end{tabular}}
\\ \hline

\pickingcell{0.10}{Same-Category Picking} &
\pickingcell{0.08}{Cookies} &
\pickingscenes{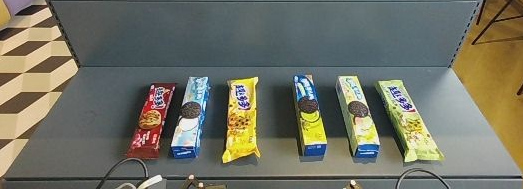} &
\parbox[c]{0.46\pickingtablewidth}{\begin{tabular}{@{}>{\raggedright\arraybackslash}p{\linewidth}@{}}
\strut Complete shelf pickup, target quantity is 1, item is the Oreo Birthday Cake Flavor\strut \\[3pt]
\hline
\strut Complete shelf pickup, target quantity is 1, item is the Oreo Matcha Ice Cream Flavor\strut \\[3pt]
\hline
\strut Complete shelf pickup, target quantity is 1, item is the Oreo Grape and Peach Dual Flavor\strut \\[3pt]
\hline
\strut Complete shelf pickup, target quantity is 1, item is the Chips Ahoy Butter Chocolate Flavor Crispy Cookies\strut \\[3pt]
\hline
\strut Complete shelf pickup, target quantity is 1, item is the Chips Ahoy Red Grape Flavor Soft Cookies\strut \\[3pt]
\hline
\strut Complete shelf pickup, target quantity is 1, item is the Chips Ahoy Matcha Chocolate Flavor Crispy Cookies\strut \\[3pt]
\end{tabular}}
\\ \hline

\pagebreak

\pickingcell{0.10}{Same-Brand Picking} &
\pickingcell{0.08}{Chips} &
\pickingscenes{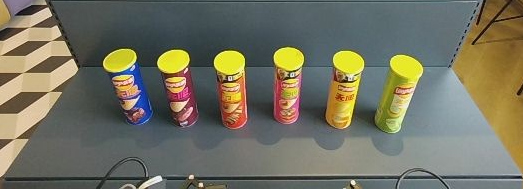} &
\parbox[c]{0.46\pickingtablewidth}{\begin{tabular}{@{}>{\raggedright\arraybackslash}p{\linewidth}@{}}
\strut Complete shelf pickup, target quantity is 1, item is the Lay's Roasted Meat Flavor Bucket Chips\strut \\[3pt]
\hline
\strut Complete shelf pickup, target quantity is 1, item is the Lay's Original Flavor Bucket Chips\strut \\[3pt]
\hline
\strut Complete shelf pickup, target quantity is 1, item is the Lay's Tomato Flavor Bucket Chips\strut \\[3pt]
\hline
\strut Complete shelf pickup, target quantity is 1, item is the Cucumber Flavor Bucket Chips\strut \\[3pt]
\hline
\strut Complete shelf pickup, target quantity is 1, item is the Black Pepper Steak Flavor Bucket Chips\strut \\[3pt]
\hline
\strut Complete shelf pickup, target quantity is 1, item is the Lay's Canister Savory Braised Pork Flavor Chips\strut \\[3pt]
\end{tabular}}
\\ \hline

\pickingcell{0.10}{Same-Brand Picking} &
\pickingcell{0.08}{Gum} &
\pickingscenes{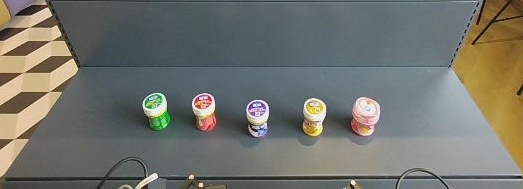} &
\parbox[c]{0.46\pickingtablewidth}{\begin{tabular}{@{}>{\raggedright\arraybackslash}p{\linewidth}@{}}
\strut Complete shelf pickup, target quantity is 1, item is the Extra Melon Flavor Gum\strut \\[3pt]
\hline
\strut Complete shelf pickup, target quantity is 1, item is the Extra Blueberry Flavor Gum\strut \\[3pt]
\hline
\strut Complete shelf pickup, target quantity is 1, item is the Extra Guava Iced Tea Flavor Gum\strut \\[3pt]
\hline
\strut Complete shelf pickup, target quantity is 1, item is the Extra Strawberry Flavor Gum\strut \\[3pt]
\hline
\strut Complete shelf pickup, target quantity is 1, item is the Extra Mint Flavor Gum\strut \\[3pt]
\end{tabular}}
\\ \hline

\pickingcell{0.10}{Same-Brand Picking} &
\pickingcell{0.08}{Instant noodles} &
\pickingscenes{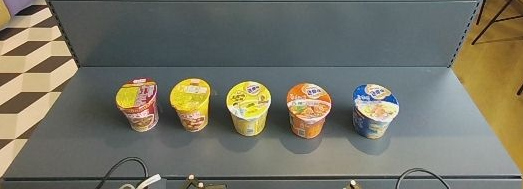} &
\parbox[c]{0.46\pickingtablewidth}{\begin{tabular}{@{}>{\raggedright\arraybackslash}p{\linewidth}@{}}
\strut Complete shelf pickup, target quantity is 1, item is the Cup Noodles Curry Beef Flavor\strut \\[3pt]
\hline
\strut Complete shelf pickup, target quantity is 1, item is the Cup Noodles Spicy Beef Flavor\strut \\[3pt]
\hline
\strut Complete shelf pickup, target quantity is 1, item is the Master Kong Old Hen Chicken Soup Noodles\strut \\[3pt]
\hline
\strut Complete shelf pickup, target quantity is 1, item is the Master Kong Shrimp and Fish Cake Noodles\strut \\[3pt]
\hline
\strut Complete shelf pickup, target quantity is 1, item is the Master Kong Spicy Beef Noodles\strut \\[3pt]
\end{tabular}}
\\ \hline
\pagebreak

\pickingcell{0.10}{Hook Restocking} &
\pickingcell{0.08}{Group 1} &
\hookscenes{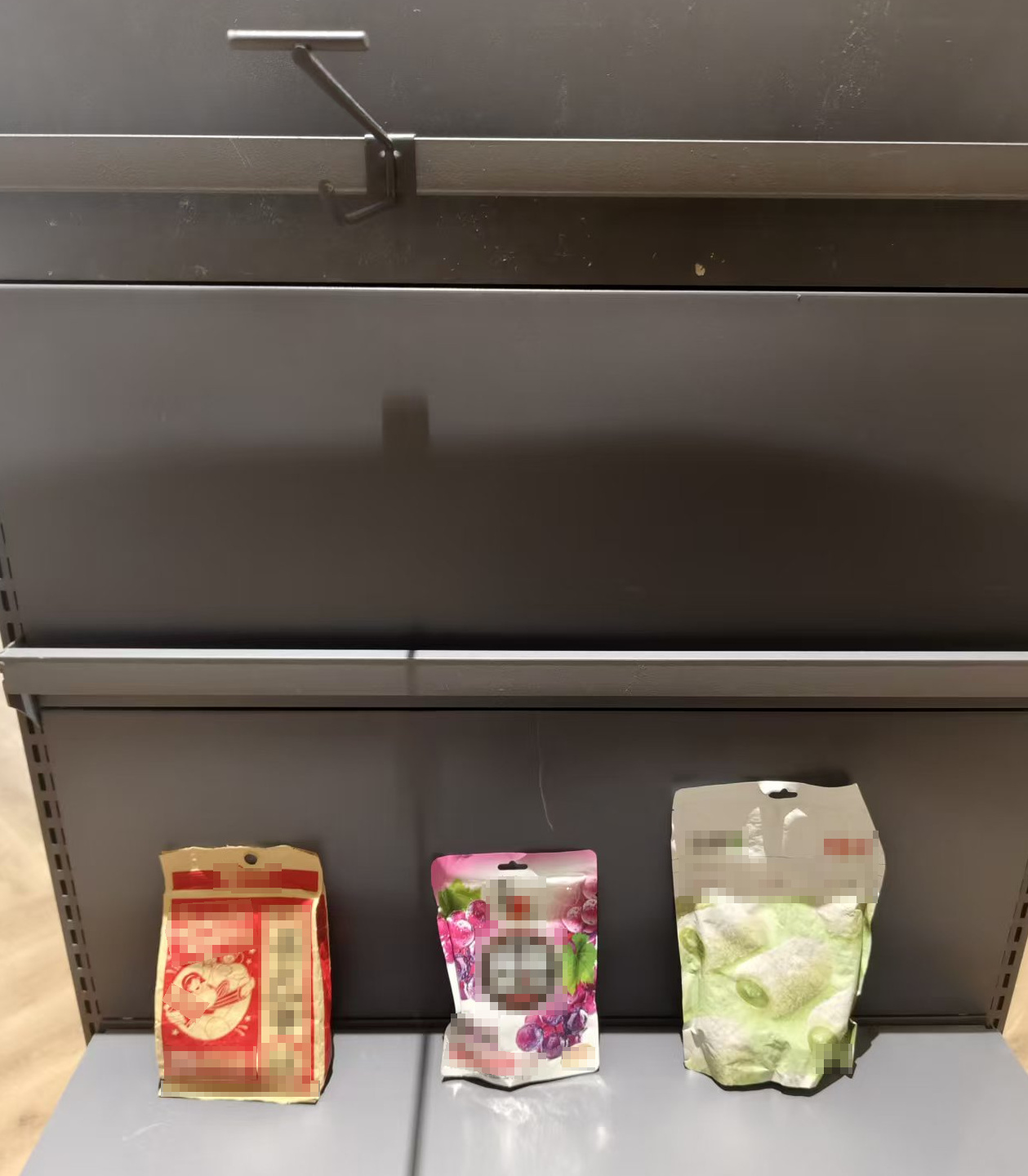} &
\parbox[c]{0.46\pickingtablewidth}{\begin{tabular}{@{}>{\raggedright\arraybackslash}p{\linewidth}@{}}
\strut Use the left arm to hang the Be \& Cheery Matcha Mochi on the hook.\strut \\[3pt]
\hline
\strut Use the left arm to hang the Qiaqia sunflower seeds (Spiced Flavor) on the hook.\strut \\[3pt]
\hline
\strut Use the left arm to hang the Xizhilang Konjac Jelly (Red Grape Flavor) on the hook.\strut \\[3pt]
\end{tabular}}
\\ \hline

\pickingcell{0.10}{Hook Restocking} &
\pickingcell{0.08}{Group 2} &
\hookscenes{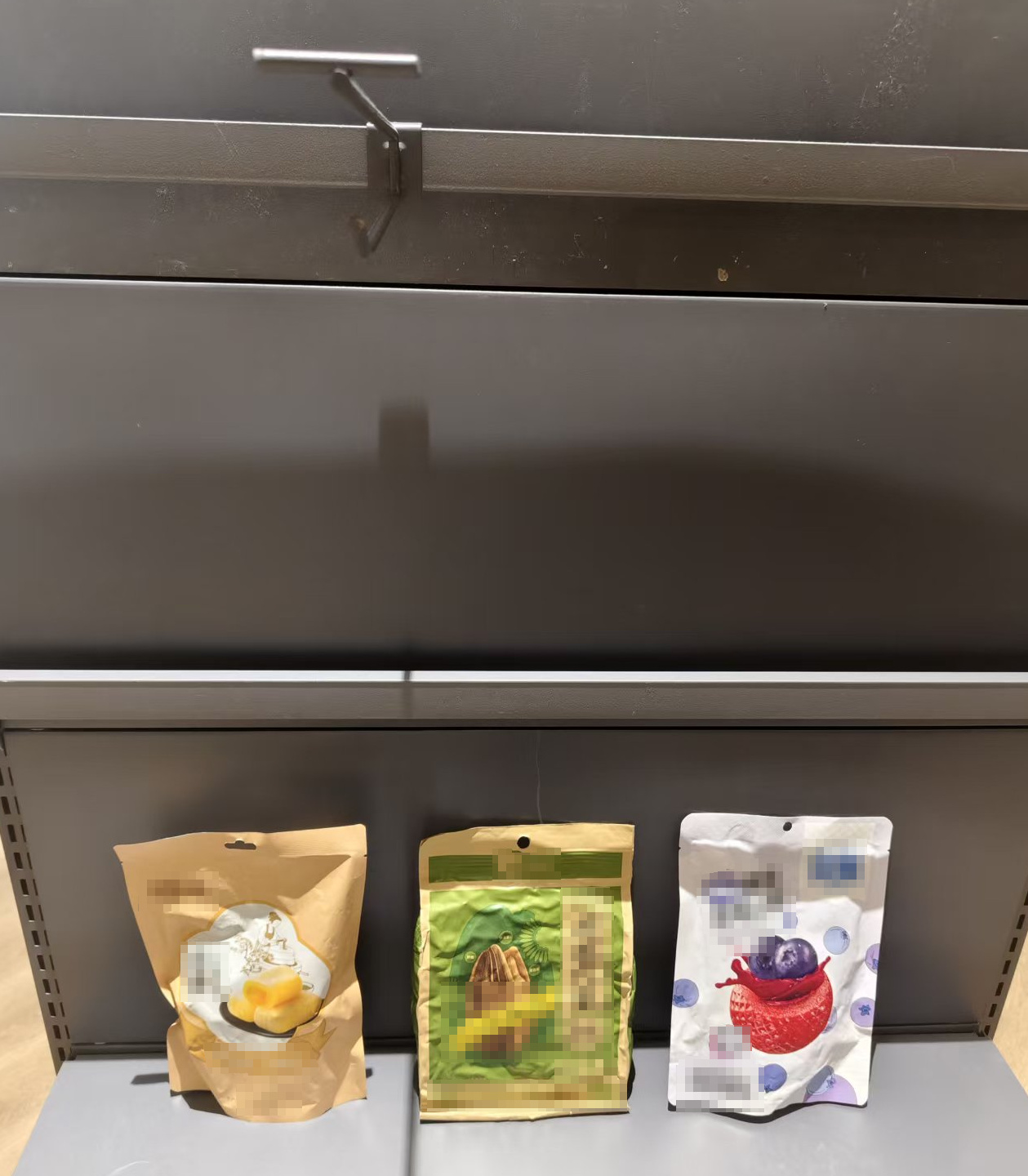} &
\parbox[c]{0.46\pickingtablewidth}{\begin{tabular}{@{}>{\raggedright\arraybackslash}p{\linewidth}@{}}
\strut Use the left arm to hang the Be \& Cheery Mango (Flavored Stuffed Mochi) on the hook.\strut \\[3pt]
\hline
\strut Use the left arm to hang the Qiaqia sunflower seeds (Original Flavor) on the hook.\strut \\[3pt]
\hline
\strut Use the left arm to hang the O'Say Hawthorn with Blueberry Filling on the hook.\strut \\[3pt]
\end{tabular}}
\\ \hline

\end{longtable}
\endgroup

\twocolumn

\section{Model Architecture of \Base{}} 
\label{app:base_architecture}
\Base{} is an internally pretrained VLA policy built from a vision-language backbone and a continuous-action diffusion transformer (DiT) head.
The backbone processes camera images and a language instruction, while the action head predicts a chunk of robot actions conditioned on the backbone's intermediate representations and proprioceptive state.
We describe the architecture and the two-stage pretraining that produces the \Base{} baseline used for LIBERO-PRO and real-world experiments.

\subsection{Vision-Language Backbone}
The backbone is initialized from Qwen3.5-VL-4B-Instruct.
Its vision encoder has 24 transformer layers, hidden width 1,024, and 16 attention heads.
Images are resized with aspect-ratio-preserving padding to $448\times448$, encoded with $16\times16$ patches, and spatially merged in $2\times2$ groups before projection to the language model's 2,560-dimensional representation space.
The language model has 32 transformer layers, with three linear-attention layers followed by one full-attention layer in each four-layer group.
Camera-view image tokens and instruction tokens are processed together using the backbone's chat template, with the robot type included in the prompt.
The autoregressive text-generation head is retained for the corrective VQA co-training in \Method{}.

\subsection{Layerwise Flow-Matching Action Head}
The action head reads the output hidden states of all 32 backbone layers.
Each layer has an independent linear projection from 2,560 to 1,280 dimensions.
The corresponding DiT block uses the action-head sequence as queries and that layer's projected backbone features as keys and values, with backbone padding positions masked from cross-attention.
This gives 32 successive cross-attention blocks, each with hidden width 1,280 and 20 attention heads of dimension 64.
An additional self-attention block is inserted after every four cross-attention blocks, giving eight self-attention blocks that mix the action-head tokens.
Each block contains a residual attention sublayer and a residual feed-forward sublayer. The attention input uses adaptive layer normalization modulated by a learned flow-time embedding.
Dropout is 0.2, including the final dropout in each block.

Robot states and actions use a common layout padded to 32 dimensions, and the model predicts $H=30$ action points.
The state encoder is a two-layer MLP, $32\rightarrow1{,}024\rightarrow1{,}280$, with a ReLU activation.
For each noisy action point, a linear layer first maps its 32 values to 1,280 dimensions.
This representation is concatenated with a 1,280-dimensional sinusoidal flow-time encoding and passed through $2{,}560\rightarrow1{,}280\rightarrow1{,}280$ linear layers with a SiLU activation between them.
Learned positional embeddings are added to the action-point embeddings.
The DiT input concatenates one state token, 32 learned future tokens, and the 30 noisy action tokens, producing a 63-token sequence.
After the final attention block, a two-layer MLP, $1{,}280\rightarrow1{,}024\rightarrow32$, with ReLU decodes the sequence. Only the final 30 positions provide the predicted action velocities.
We train these velocities with flow matching and generate action chunks using four Euler steps, as detailed in Sec.~\ref{app:training_details}.

\subsection{Two-Stage Internal Pretraining}
Both pretraining stages use the same multi-embodiment action corpus summarized in Table~\ref{tab:base_pretrain_data}.
The G2 source contains 4,290.7 hours of real-robot data and 1,224.0 hours of simulated data. The G1 source contains 14,923.4 hours of real-robot data and 30.0 hours of simulated data.
The 67.3-hour Probe source includes real-robot demonstrations and simulation tasks covering manipulation, spatial reasoning, instruction following, and LIBERO.
The total corpus duration is approximately 20,535.4 hours, obtained by summing the episode-level durations in the selected data manifests.
We reuse this corpus in both stages and sample the G2, G1, and Probe sources with probabilities 0.495, 0.495, and 0.01, respectively.
These probabilities control source exposure independently of the sources' raw durations.

\noindent\textbf{Stage 1: action-head pretraining.}
We keep the Qwen vision-language backbone frozen and optimize the action head, including its per-layer feature projections, state/action encoders, learned tokens, and action decoder, using continuous-action flow matching.
The first-stage checkpoint used for the next stage is obtained after 50,000 optimizer updates.

\noindent\textbf{Stage 2: joint VLA pretraining.}
We initialize from the first-stage checkpoint, unfreeze the vision-language backbone, and jointly optimize the backbone and action head with the same continuous-action objective and data mixture.
The optimizer and learning-rate scheduler are initialized afresh, without restoring their first-stage states.
The baseline used by \Method{} is the checkpoint at 40,000 optimizer updates of this second stage.
To initialize the LIBERO-PRO policy improvement configuration, we load this baseline's model weights and start a fresh optimizer and learning-rate schedule.
Both pretraining stages use action supervision. Corrective VQA is introduced during the subsequent policy improvement training described below.

\begin{table}[t]
    \centering
    \small
    \setlength{\tabcolsep}{5pt}
    \caption{Action corpus reused in both internal pretraining stages. Durations sum the selected episodes before training-window filtering. Sampling probabilities are identical in the two stages.}
    \label{tab:base_pretrain_data}
    \begin{tabular}{@{}lrr@{}}
        \toprule
        Source & Duration (hours) & Sampling prob. \\
        \midrule
        G2 (real + simulation) & 5,514.7 & 49.5\% \\
        G1 (real + simulation) & 14,953.4 & 49.5\% \\
        Probe (real + simulation) & 67.3 & 1.0\% \\
        \midrule
        Total & 20,535.4 & 100\% \\
        \bottomrule
    \end{tabular}
\end{table}

\section{Implementation Details of \Method{}} 
\label{app:training_details}
The following details describe the \Base{} joint-training configuration on LIBERO-PRO with successful rollouts, verified hindsight relabels, and corrective VQA.
Table~\ref{tab:revise_training} summarizes its main hyperparameters.
The separate $\pi_{0.5}$ configuration is described in Sec.~\ref{app:pi05_training}.

\subsection{Data Preparation and Sampling}
The action dataset contains successful episodes and episodes with verified hindsight instructions.
Hindsight relabeling pairs each retained full episode with its revised instruction. Action windows are sampled from the full episode.
We concatenate the valid windows from these sources and shuffle the rank-local index pool, reshuffling when it is exhausted.
Successful and relabeled action windows are sampled from this combined pool without a fixed episode-level or batch-level mixing ratio.

Each action example uses the current camera observations, task instruction, and robot state.
We do not apply random prompt augmentation.
Images are resized with aspect-ratio-preserving padding to $448\times448$.
States and actions are mapped to a common robot layout and padded to 32 dimensions.
For LIBERO, the supervised action entries are the six end-effector translation/rotation deltas and one gripper command. The other dimensions are excluded from the action loss.
Gripper actions are first mapped to $[0,1]$, with 0 denoting open and 1 closed.
The gripper-state entries are set to zero before state normalization because their recorded values are unreliable.
We then normalize state and action entries using fixed robot-specific lower and upper statistics stored as $q_{01}$ and $q_{99}$:
\begin{equation}
\widetilde{x}=2\frac{x-q_{01}}{q_{99}-q_{01}+10^{-6}}-1.
\label{eq:suppl_action_normalization}
\end{equation}
This affine transform does not clip values outside the stored range.

The model horizon is $H=30$, obtained by linearly upsampling ten raw action points by a factor of three.
We read consecutive raw points with stride one from the collected data recorded at 20\,Hz.
For consecutive points $a_i$ and $a_{i+1}$, the three targets are $a_i+\frac{k}{3}(a_{i+1}-a_i)$ for $k\in\{0,1,2\}$. The final raw point is repeated three times.
The interpolation acts on the action values, including end-effector deltas.
At inference, the output is subsampled by taking every third point after unnormalization, recovering a ten-point native-rate chunk.

Corrective VQA uses three sources: target bounding boxes, interaction points, and approach traces.
All retained examples from these sources are pooled and sampled uniformly for VQA training.
Coordinate answers are represented in $[0,1000]$ coordinates and transformed with the same image-resizing and padding geometry as their input image.
At each microstep, the loader selects one homogeneous action or VQA batch with probabilities $6/7$ and $1/7$, respectively.
The task-selection seed is shared across ranks, while examples are sharded across ranks.
Each branch uses four examples per GPU, and two microsteps are accumulated per optimizer update. The two microsteps may select different branches.
With eight GPUs, the effective global batch is therefore $4\times8\times2=64$ examples per optimizer update.

\subsection{Loss Implementation}
The continuous-action objective is the flow-matching loss in Eq.~(2).
For each action example, we reuse the backbone features for eight independent draws of Gaussian noise $\epsilon\sim\mathcal{N}(0,\mathbf{I})$ and flow time
\begin{equation}
z\sim\operatorname{Beta}(1.5,1.0),\qquad u=0.999(1-z).
\label{eq:suppl_flow_time}
\end{equation}
The head receives $uA_t+(1-u)\epsilon$, with flow time encoded using $\lfloor1000u\rfloor$, and predicts the velocity target $A_t-\epsilon$.
We compute squared error in FP32 and average over all valid batch, horizon, and action-dimension entries across the eight draws.
The mask excludes padded action dimensions. It is not a temporal-padding mask.
Consequently, the numerical loss is an MSE on the flow velocity, rather than direct regression to the clean action chunk.
The eight training draws are distinct from the four Euler integration steps used to generate actions at inference, where the step size is $1/4$.

For VQA, we tokenize conversations with the backbone's chat template and use teacher-forced autoregressive cross-entropy over assistant-answer tokens.
Every complete assistant turn is supervised, including its end-of-turn delimiter and trailing newline. Image, user-prompt, and padding positions are ignored.
The maximum tokenized sequence length is 1,024.
Sequences exceeding this limit are truncated at the tail, and an incomplete final assistant turn receives no supervision.
The selected action loss has weight $\lambda_a=1.0$, and the selected VQA loss has weight $\lambda_v=0.1$.
Together with the sampling probabilities, these instantiate Eq.~(4) with $\rho=6/7$.

\subsection{Optimization and Runtime}
We update all policy parameters during co-training, with both action and VQA losses propagating through the shared backbone.
We train for 35,000 optimizer updates using AdamW with $\beta_1=0.9$, $\beta_2=0.95$, $\epsilon=10^{-8}$, weight decay $10^{-8}$, and global gradient-norm clipping at 1.0.
The base peak learning rate is $2.5\times10^{-5}$, multiplied by 0.4 for the backbone and 4.0 for the action head, including its per-layer feature projections.
The resulting group peaks are $10^{-5}$ and $10^{-4}$, respectively.
The trainer converts its per-sample learning-rate argument back to these group rates using the GPU count and microbatch size. Gradient accumulation does not introduce another learning-rate multiplier.
We warm up linearly from zero for 5,000 updates, then apply cosine decay to 10\% of each peak by update 30,000.
These minimum rates, $10^{-6}$ for the backbone and $10^{-5}$ for the action head, are held for the remaining 5,000 updates.
All step counts here denote optimizer updates, corresponding to 70,000 microsteps in total.

Training runs on eight NVIDIA H100 GPUs using BF16 mixed precision and DeepSpeed ZeRO stage 2 without CPU offloading.
DeepSpeed performs gradient accumulation and loss scaling, with communication overlap and contiguous gradient buffers enabled.
FlashAttention 2 and Liger kernels are enabled. Gradient checkpointing and model compilation are disabled.
Each process uses eight data-loading workers and pinned host memory, with incomplete batches dropped.
The default seed is 42, and the rank-specific training seed is $42+\mathrm{rank}$. Full deterministic execution is disabled.
Checkpoints are saved in safetensors format every 10,000 optimizer updates and at the end of training.

\begin{table}[t]
    \centering
    \small
    \setlength{\tabcolsep}{3pt}
    \caption{Hyperparameters of the \Base{} LIBERO-PRO joint-training configuration. Batch sizes are per GPU unless stated otherwise. All schedule steps are optimizer updates.}
    \label{tab:revise_training}
    \begin{tabular}{@{}p{0.49\columnwidth}p{0.47\columnwidth}@{}}
        \toprule
        Parameter & Value \\
        \midrule
        Trainable modules & Full backbone and action head \\
        Image resolution & $448\times448$ \\
        State/action padded dimension & 32 / 32 \\
        Raw / model action horizon & 10 / 30 \\
        VQA sequence limit & 1,024 tokens \\
        Action : VQA batch probability & $6:1$ \\
        Action / VQA loss weight & 1.0 / 0.1 \\
        Noise--time draws per example & 8 \\
        Inference Euler steps & 4 \\
        Action / VQA microbatch & 4 / 4 \\
        Gradient accumulation & 2 microsteps \\
        Effective global batch & 64 examples per update \\
        Backbone / action peak LR & $10^{-5}$ / $10^{-4}$ \\
        AdamW $(\beta_1,\beta_2)$ & $(0.9,0.95)$ \\
        AdamW epsilon / weight decay & $10^{-8}$ / $10^{-8}$ \\
        Gradient-norm clip & 1.0 \\
        Warmup / cosine endpoint & 5,000 / 30,000 \\
        Minimum / peak LR ratio & 0.1 \\
        Total training updates & 35,000 \\
        Training hardware & 8 NVIDIA H100 GPUs \\
        Precision / distributed strategy & BF16 / ZeRO-2 \\
        \bottomrule
    \end{tabular}
\end{table}

\subsection{Joint Training with \texorpdfstring{$\pi_{0.5}$}{pi0.5} on LIBERO-PRO}
\label{app:pi05_training}
We initialize the first improvement iteration from a LIBERO-adapted $\pi_{0.5}$ checkpoint and update the full vision-language backbone and continuous-action expert.
The first-iteration action pool combines replay data with successful rollouts and verified hindsight-relabeled episodes.
Its VQA manifest includes target bounding boxes, interaction points, and approach traces, with coordinates transformed consistently with the $448\times448$ aspect-ratio-preserving image padding.
States and model actions are padded to 32 dimensions.
As in the \Base{} configuration, ten raw action points are linearly interpolated to a model horizon of 30; inference subsamples every third predicted point to recover the ten-point chunk.
The tokenizer includes the normalized robot state in the instruction prefix, and the maximum token length for action prefixes and VQA conversations is 512.
Image augmentation that would alter the coordinate annotations is disabled for VQA.

We sample homogeneous action and VQA microbatches with probabilities $6/7$ and $1/7$.
Each microbatch contains four examples per GPU, and two microsteps are accumulated per optimizer update, giving an effective batch of eight examples per GPU per update.
All three improvement iterations use $\lambda_a=1.0$ and $\lambda_v=0.1$, with the same $6{:}1$ action-to-VQA sampling ratio.
The action objective uses continuous-action flow matching, and VQA uses autoregressive answer-token supervision through the shared backbone.

The training configuration specifies 35,000 optimizer updates per iteration.
AdamW uses $\beta_1=0.9$, $\beta_2=0.95$, $\epsilon=10^{-8}$, weight decay $10^{-10}$, and gradient-norm clipping at 1.0.
The learning rate warms up linearly for 5,000 updates to $7.5\times10^{-5}$ and then decays with a cosine schedule to $7.5\times10^{-6}$ at update 35,000.
Training uses BF16, distributed data parallelism, and gradient checkpointing for the backbone and action expert.
Each process uses eight data-loading workers and pinned host memory; checkpoints are saved every 10,000 optimizer updates and at the end of training.
Subsequent iterations initialize model weights from the preceding iteration's checkpoint.

\begin{table}[t]
    \centering
    \small
    \setlength{\tabcolsep}{3pt}
    \caption{The $\pi_{0.5}$ LIBERO-PRO joint-training configuration. Batch sizes are per GPU; schedule steps are optimizer updates.}
    \label{tab:pi05_training}
    \begin{tabular}{@{}p{0.49\columnwidth}p{0.47\columnwidth}@{}}
        \toprule
        Parameter & Value \\
        \midrule
        Trainable modules & Full backbone and action expert \\
        Image resolution & $448\times448$ \\
        State/model action dimension & 32 / 32 \\
        Raw/model action horizon & 10 / 30 \\
        Prefix/VQA token limit & 512 / 512 \\
        Action : VQA batch probability & $6:1$ \\
        Action/VQA loss weight, all iterations & 1.0 / 0.1 \\
        Action/VQA microbatch & 4 / 4 \\
        Gradient accumulation & 2 microsteps \\
        Peak/minimum learning rate & $7.5\times10^{-5}$ / $7.5\times10^{-6}$ \\
        AdamW $(\beta_1,\beta_2)$ & $(0.9,0.95)$ \\
        AdamW epsilon/weight decay & $10^{-8}$ / $10^{-10}$ \\
        Gradient-norm clip & 1.0 \\
        Warmup/total updates & 5,000 / 35,000 \\
        Gradient checkpointing & Enabled \\
        Precision/distributed strategy & BF16 / DDP \\
        \bottomrule
    \end{tabular}
\end{table}

\section{Implementation Details of Baselines} 
We compare with four post-training baselines, all evaluated against \Method{} on the LIBERO-PRO task-perturbation subset.
Each baseline uses the same number of rollouts as \Method{} on this subset, ensuring a fair comparison under matched rollout budgets.
For task-perturbation comparisons, each checkpoint is evaluated on 50 held-out initial states for each of the 40 tasks across Spatial, Object, Goal, and LIBERO-10, totaling $40\times50=2{,}000$ episodes per perturbation and $10{,}000$ across all five perturbations. Rollout scenes are disjoint from the test scenes.

\paragraph{RFT.}
RFT~\cite{yuan2023scaling} performs success-based self-training, as in RoboCat~\cite{bousmalis2023robocat} and SOAR~\cite{zhou2024soar}.
At each iteration, we retain successful on-policy trajectories and fine-tune the policy with its continuous-action flow-matching objective, initializing from the preceding iteration's model weights with a fresh optimizer and learning-rate schedule.
It updates the full backbone and action head for 35,000 optimizer steps with AdamW, using peak learning rates of $10^{-5}$ and $10^{-4}$, respectively.
We train on eight NVIDIA H100 GPUs with a per-GPU batch size of four and two-step gradient accumulation, giving an effective global batch size of $4\times8\times2=64$ examples per optimizer update.
Learning rates warm up for 5,000 steps, decay with a cosine schedule to 10\% of their peaks at step 30,000, and remain at those minima for the final 5,000 steps.
Action preprocessing, chunk representation, and flow-matching noise sampling follow Sec.~\ref{app:training_details}.

\paragraph{PLD.}
We implement PLD~\cite{xiao2025pld} by freezing the base VLA and training a separate residual RL specialist for each task-perturbation pair with successful base-policy rollouts as offline data.
The specialist conditions on head- and wrist-camera images resized to $128\times128$, an eight-dimensional robot state, and the base action.
Its Gaussian actor predicts a tanh-bounded six-dimensional arm correction scaled by $\xi=0.5$.
The combined arm action is clipped to $[-1,1]$, while the binary gripper command follows the base policy.
Our reproduction uses randomly initialized ResNetV1-10 visual encoders and MLPs with three 256-unit hidden layers for the actor and twin critics.
We warm-start the critics with 20,000 Cal-QL-style updates with conservative-loss weight 1.0, then use clipped double-Q SAC with automatic entropy tuning and equal offline/online batch sampling.
The main hyperparameters are batch size 256, replay capacity 250,000, discount $\gamma=0.99$, AdamW learning rate $3\times10^{-4}$, target-update rate $\tau=0.005$, and a $2{:}1$ critic-to-actor update ratio.
Online collection begins with base-only warm-up episodes.
Subsequent episodes probe with the base policy for a random duration of up to 60\% of the task horizon before enabling residual control.
Finally, successful hybrid trajectories are distilled into the base VLA through action-only SFT initialized from the base-policy weights.

\paragraph{GRPO.}
We implement GRPO~\cite{shao2024deepseekmath,liu2025rlgeneralization} in RLinf using binary simulator success rewards, without a critic or reference-policy KL penalty.
On-policy rollouts are grouped by task and initial state, with independent exploration noise within each group.
Rewards are normalized within each group to obtain advantages, and groups with mean success outside $[0.1,0.9]$ are excluded from the original-task update.
We optimize the clipped policy objective with clipping parameter $\epsilon=0.2$, using one optimization epoch per rollout batch.
Only the action expert and action/time projections are updated; the vision-language backbone remains frozen.
Training uses AdamW with learning rate $10^{-6}$, betas $(0.9,0.95)$, weight decay $0.01$, and gradient-norm clipping at 1.0.
A per-GPU microbatch of eight on eight GPUs with eight-step gradient accumulation gives a global batch of 512 action-block samples.
Rollouts use ten flow-SDE denoising steps with noise level 0.5, and policy likelihoods are evaluated on a sampled denoising transition.
We maintain FP32 master weights and Adam states and reject proposed updates whose mean conditional-transition KL relative to the rollout policy exceeds 0.01, restoring both model and optimizer states.
The episode horizon is 400 environment steps.

\paragraph{LfH.}
Learning from Hindsight (LfH)~\cite{xu2026lfh} augments GRPO with VLM-based hindsight instruction relabeling to learn from failed trajectories.
We implement LfH by augmenting the same GRPO training procedure with online instruction and reward relabeling.
For each group whose original-task mean success is below $\eta=0.8$, we uniformly select one failed trajectory as an anchor and provide up to 24 uniformly sampled main-camera frames, including the initial and final frames, together with the scene object list to a frozen VLM.
Our reproduction uses \texttt{gpt-6.1-sol} with medium reasoning effort to generate one instruction describing the behavior actually achieved by the anchor.
We discard \texttt{Nothing} labels and instructions identical to the original instruction, then score all group members against the shared hindsight instruction, mapping \texttt{yes}, \texttt{no}, and \texttt{unsure} to rewards of 1, 0, and 0.5, respectively.
Groups with nonconstant hindsight rewards provide an additional group-normalized policy-gradient signal, including groups that failed entirely under the original instruction.
The hindsight branch reuses the recorded observations and denoising transitions while replacing the instruction, with local importance ratio
$\tilde r_{i,t}=\pi_\theta(a_{i,t}\mid o_{i,t},g')/\pi_{\theta_{\mathrm{old}}}(a_{i,t}\mid o_{i,t},g)$;
the denominator therefore retains the original rollout instruction.
Following the loss formulation in the paper's appendix, we minimize
$L_{\mathrm{GRPO}}+\lambda\min(L_{\mathrm{H\text{-}GRPO}},c)$,
using fixed $\lambda=0.1$ and $c=1.0$ in our reproduction.
The cap is applied to the globally aggregated hindsight loss before weighting.
All other rollout, optimization, precision, and KL-guard settings match the GRPO baseline.

\section{Prompt for VLM Annotation}
\label{app:vlm_prompts}
The following templates organize the VLM annotation procedure in Sec.~4 into an assessor (Box~\ref{box:assessor_prompt}), a diagnosis-conditioned annotator (Box~\ref{box:annotator_prompt}), and a per-answer filter (Box~\ref{box:filter_prompt}).
We consolidate the separate bounding-box, point, and trace grounding prompts, and extend them with failure diagnosis, adaptive guidance selection, and VQA generation in both numerical-value and natural-language modalities.
Braced placeholders are filled with the corresponding rollout data. Frame identifiers refer to the supplied images, not to newly generated views.

\subsection{Assessor: Outcome Assessment and Failure Diagnosis}
The assessor uses four uniformly sampled historical head-camera frames and the terminal frame.
Its output fields \texttt{success}, \texttt{error\_category}, and \texttt{failure\_description} correspond to $s_\tau$, $c_\tau$, and $r_\tau$, respectively.
For simulator rollouts, the supplied environment outcome is authoritative, and only failed rollouts require diagnosis.

\begin{promptbox}[label=box:assessor_prompt]{Prompt for the Assessor}
You are an assessor of instruction-conditioned robot manipulation. Evaluate the observed outcome and, for a failed rollout, diagnose the error that prevents completion of the original instruction.

\textbf{Input.}\newline
Original instruction: \{instruction\}\newline
Chronological head-camera frames with identifiers: \{frames\}\newline
Environment outcome, if available: \{environment\_outcome\}

\textbf{Outcome assessment.}
Treat the original instruction as authoritative for the object, destination, spatial relation, arm, transfer direction, and required sequence of operations. Use early frames to establish object identity and initial relations. Use the terminal state to establish completion. An action that is temporarily achieved and then undone is incomplete.

Set success to 1 only if all requested operations and constraints are satisfied. For picking, the specified gripper must securely control the intended item, which is lifted or clearly displaced from its initial support. Touching an object or closing an empty gripper is insufficient. For placing, the item must be released and stably supported at the instructed destination. Hovering over it, remaining held, or resting on a container rim does not satisfy placement into that container. For passing, the receiving hand must hold the item and the source hand must release it in the instructed direction. For opening, closing, activating, or reorienting, verify the requested final object state. Completing one substep does not complete a multi-step instruction.

If an environment outcome is supplied, copy it to success without reconsidering it. In diagnosis-only mode, it is 0. Otherwise, insufficient visual evidence of completion gives success = 0. State what cannot be verified.

\textbf{Failure diagnosis.}
For success = 0, choose one category:\newline
1. \textbf{goal\_mismatch}: the robot visibly pursues an object, destination, relation, arm, or operation inconsistent with the instruction. An attempted wrong-target action is enough. It need not have succeeded.\newline
2. \textbf{execution\_failure}: the robot attempts the intended goal but fails to achieve it, for example through an obstructed approach, missed or unstable grasp, unsuitable contact part, poor alignment, incorrect release, or incomplete motion. Grasping the correct teapot by its body when its handle is needed for pouring is an execution failure.

When errors coexist, report the earliest visible error that explains failure of the instructed task. Do not infer a goal mismatch from lack of progress alone. Use execution\_failure and describe the uncompleted operation and evidence limitation. Describe the intended target or state, the observed deviation, and the relevant frame identifiers. Keep the description concise and grounded in visible evidence.

\textbf{Output.}
Return only one valid JSON object:\newline
\{\newline
\hspace*{1em}"success": 0,\newline
\hspace*{1em}"error\_category": "execution\_failure",\newline
\hspace*{1em}"failure\_description": "<concise visual diagnosis>"\newline
\}\newline
Replace the example values with your judgment. For success = 1, set error\_category to null and failure\_description to an empty string. For success = 0, error\_category must be goal\_mismatch or execution\_failure.
\end{promptbox}

\subsection{Annotator: Diagnosis-Conditioned Corrective VQA}
The annotator jointly selects the relevant guidance dimensions and constructs frame-grounded VQA pairs under the original instruction.
Bounding boxes, interaction points, and paths remain distinct answer types within this unified prompt. A point or path does not require a bounding-box VQA pair to be selected.
The gripper convention below follows the normalized action space in Sec.~\ref{app:training_details}: 0 denotes open and 1 denotes closed.

\begin{promptbox}[label=box:annotator_prompt]{Prompt for the Annotator}
You are a corrective embodied VQA annotator. Given a failed rollout and its diagnosis, generate visual questions and answers that teach how the robot should proceed with the original task in each supplied frame.

\textbf{Input.}\newline
Original instruction: \{instruction\}\newline
Chronological head-camera frames with identifiers: \{frames\}\newline
Error category: \{error\_category\}\newline
Failure description: \{failure\_description\}\newline
Gripper command convention: 0 = open, 1 = closed.

\textbf{Step 1: Determine the current task phase.}
Use the sequence to resolve object identity, initial spatial relations, and completed substeps. Ground every answer in its own frame. For combined pick-and-place tasks, an empty gripper normally indicates picking, while a gripper holding the intended object indicates the pending placement phase. A held wrong object does not justify treating the intended pick as completed. Skip completed tasks and frames showing only post-completion retraction or reset. If only a substep is complete, consider the next unfinished substep. Do not annotate objects needed only in later phases.

\textbf{Step 2: Select guidance from the diagnosis.}
Choose one or more of target, approach, and interaction for each usable frame:\newline
1. \textbf{target} (what to manipulate): prioritize this for goal\_mismatch, correcting the intended object or destination rather than describing the wrong one. Also select it when resolving the current phase's target is necessary for an execution correction.\newline
2. \textbf{approach} (how to approach): select this for an unsuitable approach route, wrong approach direction, or obstruction between the current gripper and the intended interaction location.\newline
3. \textbf{interaction} (how to interact): select this for unsuitable grasp or contact parts, unstable grasping, missed activation, placement or alignment errors, or incorrect gripper opening/closing.

Execution failures can require approach, interaction, or both. A goal mismatch can also require approach or interaction guidance when supported by the diagnosis and frame. Do not generate all dimensions automatically. Select only corrective guidance relevant to the diagnosed error and current phase.

\textbf{Step 3: Ground the selected numerical answers.}
Use integer coordinates in [0,1000] over the entire current image, with (0,0) at the top-left and (1000,1000) at the bottom-right. Positive x points right and positive y points down. Do not mix frames or use a crop-relative coordinate system.

\textbf{Target grounding: bounding box.}
Return [x1,y1,x2,y2], with x1 < x2 and y1 < y2, tightly enclosing one visible target. For picking, box the instructed source object. For placing into/on a named container or object, box the destination container/opening or supporting surface. For relative placement, box the compact visible landing region on the instructed side of the reference object, rather than the reference or held object. Do not box the whole table, robot parts, airspace, or a fully occluded target. Disambiguate similar instances using all instructed attributes and spatial cues. Use early frames for initial-position references.

\textbf{Approach guidance: ordered path.}
Return 5--12 waypoints [[x1,y1],\ldots,[xL,yL]] in future time order. Start at the center between the active gripper's visible finger pads, not its wrist or the held object's center. Honor any specified arm. For a single-arm robot, use its only gripper. When no arm is specified on a dual-arm robot, choose a visible gripper with a clear route to the intended interaction location. End at that location. Plan a smooth approach with clearance for the gripper and any held object. Detour around visible obstacles and do not pass through or push them. Use the current phase's contact or landing point as the endpoint. If the gripper start or a plausible approach cannot be localized, omit approach guidance.

\textbf{Interaction guidance: points, direction, or gripper state.}
Choose the numerical answer type appropriate to the correction:\newline
1. \textbf{points}: return one or more labeled grasp, contact, landing, or alignment points as [[x1,y1],\ldots,[xK,yK]]. Prefer visible functional parts with finger clearance, such as a teapot handle, bowl rim, drawer handle, or the relevant button/knob. Placement points lie in the destination opening or on the intended support surface. Identify each point and its order in the question. Do not use a geometric center when a suitable functional part is visible.\newline
2. \textbf{direction}: return a signed image-plane displacement [dx,dy], with integer components in [-1000,1000]. Identify the moving point and destination point in the question, and compute destination minus moving point in the same [0,1000] coordinate system. For hook restocking, identify the bag-hole center and hook tip, then use hook tip minus bag-hole center to specify the bag's alignment motion. This is a 2D displacement, not a unit vector or a 3D action.\newline
3. \textbf{gripper\_state}: return 0 or 1 for the required next gripper command, using 0 for open/release and 1 for close/hold. The answer specifies the appropriate command for the current phase, rather than simply reporting the observed state.

Contact and alignment points must lie on visible relevant object parts, openings, or support surfaces. A placement point/path may be valid on an empty support surface even when no meaningful target box is available. Do not invent hidden geometry or coordinates.

\textbf{Step 4: Construct paired VQA modalities.}
For each selected dimension, generate a numerical-value VQA pair and a matching natural-language VQA pair. Include the original instruction, current phase, and requested answer type in each question. Make it answerable from the current image and question alone, without requiring the diagnosis, other frames, future outcomes, or an overlay. Incorporate references needed to disambiguate the target or phase without revealing the answer.

Numerical answers contain only the requested coordinates or binary command. Natural-language answers describe the same correction using visible appearance and spatial relations, a route, or an interaction such as grasping the handle or opening to release, without coordinate numbers. Ask one answer type per question. Points and direction can use separate pairs. Specify the intended correction under the original instruction. If either modality cannot be grounded, omit that dimension for the frame.

\textbf{Output.}
Return only valid JSON with an annotations array. Each entry has the following fields. Repeat entries for all selected frames, dimensions, and both modalities:\newline
\{\newline
\hspace*{1em}"annotations": [\{\newline
\hspace*{2em}"frame\_id": "<supplied frame identifier>",\newline
\hspace*{2em}"phase": "<current unfinished phase>",\newline
\hspace*{2em}"guidance": "<target, approach, or interaction>",\newline
\hspace*{2em}"modality": "<numerical or natural\_language>",\newline
\hspace*{2em}"answer\_type": "<requested answer type>",\newline
\hspace*{2em}"question": "<instruction-conditioned question>",\newline
\hspace*{2em}"answer": "<replace with the answer value>"\newline
\hspace*{1em}\}]\newline
\}\newline
For numerical entries, replace the answer placeholder with a JSON array for bbox, trace, points, or direction, or an integer for gripper\_state. Do not quote numerical values. For natural\_language entries, use answer\_type = text and a short answer string. Return an empty annotations array when no grounded corrective pairs can be produced.
\end{promptbox}

\subsection{Filter: Per-Answer Verification}
The filter checks each candidate against the instruction, question, and current frame, with an additional overlay for coordinate answers.
It distinguishes semantic correctness from spatial localization/plausibility or visible support for all answer types.
The output \texttt{accept} corresponds to $z_{t,m}$ in Eq.~(5). Only accepted entries are retained.

\begin{promptbox}[label=box:filter_prompt]{Prompt for the Filter}
You are an impartial judge of corrective embodied VQA quality. Evaluate one candidate answer independently. The annotator's confidence is not evidence of correctness.

\textbf{Input.}\newline
Original instruction: \{instruction\}\newline
Current head-camera frame: \{image\}\newline
Candidate metadata, question, and answer: \{candidate\_json\}\newline
Coordinate overlay and legend, when applicable: \{overlay\}\newline
Applicable annotation rules: \{grounding\_rules\}

Judge only the supplied candidate. Ignore absent answer types and guidance dimensions. The raw frame supplies evidence. The overlay is a prediction to verify, not ground truth.

\textbf{Common checks.}
Check that the question is self-contained and consistent with the original instruction and current phase. The answer must address the question and specify the intended correction. Reject wrong targets/phases, irrelevant actions, and unsupported hidden geometry or future-frame references. Verify the answer type, format, and coordinate/gripper conventions.

\textbf{Answer-specific checks.}\newline
1. \textbf{bbox}: check target semantics, instance disambiguation, and tight localization on the intended visible object, container, or relative-placement landing region. Reject boxes on distractors, the whole table, robot parts, or empty air.\newline
2. \textbf{points}: check that every point has the requested role and order and lies on the appropriate visible grasp/contact part, container opening, support surface, or alignment landmark. Check action suitability, functional affordance, and visible clearance.\newline
3. \textbf{trace}: check the intended target and active arm, the start at the current gripper center, the endpoint at the intended interaction location, temporal ordering, and spatial plausibility. Reject wild jumps, routes through visible obstacles, or endpoints inconsistent with the corrective question. Do not infer 3D feasibility beyond the visible evidence.\newline
4. \textbf{direction}: check the moving and destination landmarks, displacement sign, and destination-minus-moving-point calculation. Check that moving in the stated image-plane direction reduces the requested alignment error.\newline
5. \textbf{gripper\_state}: check that 0 means open/release and 1 means close/hold, and that the proposed next command suits the task phase.\newline
6. \textbf{text}: check target identity, visible attributes and spatial relations, or the proposed route/contact/release behavior, as appropriate. Require consistency with the image, instruction, and question. A plausible generic answer without sufficient visual grounding is insufficient.

\textbf{Decision.}
Assign semantic\_score and grounding\_score in [0.0,1.0], with brief reasons. Semantic score measures instruction/question consistency and action suitability. Grounding score measures localization, visible support, or spatial plausibility. Overall score is the minimum of the two.

Set accept = 1 only when all applicable checks pass with sufficient visual evidence. Otherwise set accept = 0. Use these checks, not an unstated score threshold. Reject candidates needing revision without silently replacing their answers.

\begin{minipage}{\linewidth}
\textbf{Output.}
Return only one valid JSON object:\newline
\{\newline
\hspace*{1em}"semantic\_score": 0.0,\newline
\hspace*{1em}"semantic\_reason": "<brief reason>",\newline
\hspace*{1em}"grounding\_score": 0.0,\newline
\hspace*{1em}"grounding\_reason": "<brief reason>",\newline
\hspace*{1em}"overall\_score": 0.0,\newline
\hspace*{1em}"accept": 0,\newline
\hspace*{1em}"reason": "<brief final judgment>"\newline
\}\newline
Replace the example values with your judgment.
\end{minipage}
\end{promptbox}

\section{Case Study}
\label{app:case_study}
We provide supplementary videos illustrating the iterative improvement process of \Method{} on LIBERO-PRO and its real-world performance relative to RFT.

The five videos in \texttt{demos/libero\_pro/} each present two failed rollouts produced by intermediate policies during iterative improvement, together with the corresponding failure diagnoses and corrective VQA annotations.
These examples illustrate how observed failures are translated into visual supervision for subsequent policy training.
Each video also includes a successful test rollout from the final policy, connecting the intermediate failures and their corrective supervision to the behavior of the improved model.

The videos in \texttt{demos/store\_task/} compare RFT and \Method{} on shelf picking and Hook Restocking.
The four shelf-picking videos feature milk, tea, chips, and instant noodles, illustrating instruction-conditioned target selection and grasp execution among neighboring products.
The Hook Restocking video compares the methods on hanging a packaged item on a hook, which requires aligning the package hole with the hook tip and releasing the item onto the hook.
Together, these videos provide qualitative comparisons of target selection and precise interaction, complementing the quantitative real-world results.


\end{document}